\documentclass[10pt,twocolumn,letterpaper]{article}

\usepackage[pagenumbers]{cvpr}

\newcommand{\zc}[1]{#1}

\usepackage{enumitem}

\usepackage{colortbl}
\definecolor{excludedrow}{gray}{0.9}
\newcommand{\methodseparator}{\arrayrulecolor{black!40}\midrule[0.35pt]\arrayrulecolor{black}}

\usepackage{adjustbox}
\usepackage{multirow}
\usepackage{makecell}

\makeatletter
\newcommand{\oursrowshade}{\rlap{\color{gray!10}\vrule width\linewidth height\ht\@arstrutbox depth\dp\@arstrutbox}}
\newcommand{\excludedrowshade}{\rlap{\color{excludedrow}\vrule width\linewidth height\ht\@arstrutbox depth\dp\@arstrutbox}}
\makeatother

\definecolor{rankOne}{HTML}{BDD7EC}
\definecolor{rankTwo}{HTML}{D8E7F3}
\definecolor{rankThree}{HTML}{EAF2F8}
\definecolor{rankFour}{HTML}{F5F8FB}

\definecolor{cvprblue}{rgb}{0.21,0.49,0.74}
\usepackage[pagebackref,breaklinks,colorlinks,allcolors=cvprblue]{hyperref}

\def\confName{CVPR}
\def\confYear{2027}

\title{Surface-Anchored Correspondence Injection for Video Reshooting}

\author{Boying Li \quad Cheng Zhang$^{\dagger}$ \quad Meng Wei \quad Jianfei Cai\\[0.5em]
Monash University
}

\begin{document}
\maketitle
{\let\thefootnote\relax\footnotetext{$^{\dagger}$Corresponding author.}}

\begin{abstract}
Video reshooting aims to change the camera trajectory of an existing video while preserving the recorded event.
High-quality results depend on stable correspondence between source and target views in space, time, and appearance.
Existing methods either leave this correspondence implicit or inject it indirectly through warped source renderings.
We instead propose a new paradigm, in which a framework anchors source--target correspondence to observed surfaces and injects it directly into the network.
First, a proposed unified camera--geometry positional encoding places local ray frames at observed surfaces, establishing token-level correspondence within attention, and reduces to its camera-only form where no surface is observed, maintaining reliable camera control under large camera motion.
Second, we introduce surface-anchored noise, which transports information from the source video into the target views and, with the rendered source appearance, turns the starting state into a dense, cross-view carrier of spatial, temporal, and appearance correspondence.
Injecting correspondence through both positional encoding and noise aligns the model's internal interactions with its generative starting state, enabling high-fidelity reshooting that is spatially aligned, temporally faithful, and appearance-consistent.
Extensive experiments demonstrate that our method improves camera control and source-content preservation over state-of-the-art reshooting methods while maintaining strong temporal consistency across diverse and challenging camera trajectories, with only $3.8\%$ additional parameters.
\\[2pt]Project page: {\urlstyle{same}\url{https://leeby68.github.io/SurfShot/}}
\end{abstract}

\vspace{-8pt}
\section{Introduction}
\label{sec:introduction}

Video diffusion models now generate visually rich and temporally coherent videos~\cite{cogvideox,hunyuanvideo,wan}, and camera-conditioned methods offer increasingly explicit control over how scenes are viewed~\cite{motionctrl,cameractrl,ucpe}.
Extending such control to existing videos enables \emph{video reshooting}, where a generator follows a new camera trajectory while preserving the content and dynamics of a recorded event, allowing creators to revise a shot after capture~\cite{recapture,recammaster,trajectorycrafter}.
The central objective is to change how an event is observed while preserving the event itself.

Faithful reshooting requires \emph{spatial}, \emph{temporal}, and \emph{appearance} correspondence: source content must appear at the right target locations, evolve as in the recorded event, and retain its visual identity.
These coupled properties all rest on stable correspondence between source and target views, while content never observed in the source, such as disoccluded regions, must come from the generative prior.

Recent reshooting methods ground generation in source-video geometry, rendering depth-lifted point clouds~\cite{trajectorycrafter}, 4D point clouds with persistent static points~\cite{vista4d,manifold4d}, or persistent 3D point tracks~\cite{holo4d} into the target views as guidance.
Correspondence is thus conveyed only indirectly, as source observations projected onto target locations, and the generator receives no explicit relation between source and target tokens, leaving it to infer one, which becomes unreliable under large camera motion and fine dynamics.

Other methods condition generation on the source video and camera encodings~\cite{recammaster,cameraanything}.
Camera-only encodings, from Pl\"ucker rays~\cite{cameractrl,redirector} to the relative ray encoding of UCPE~\cite{ucpe}, whose ray frames are anchored at camera centers, describe how tokens observe the scene but not which surfaces they observe, leaving source--target correspondence to be inferred from data.
Projection-based encodings add depth through projected image coordinates~\cite{rayrope,crepe}, which collapses 3D metric relations and relative viewing angles into 2D offsets.
In this work, we ask \emph{how observed scene surfaces can make source--target correspondence explicit in both attention and the starting state of generation, rather than only through projected guidance, without collapsing its 3D structure}.

To address this, we propose a new paradigm for video reshooting that injects source--target correspondence directly into the network rather than conveying it as projected guidance, grounding both attention and the starting state in the same observed surfaces.
First, we extend UCPE's relative ray encoding~\cite{ucpe} with scene geometry into a \emph{unified camera--geometry positional encoding} that anchors each token's local frame at its observed surface point.
Relative transforms between tokens then retain their full $\mathrm{SE}(3)$ relation, so tokens observing the same point coincide and correspondence is given explicitly rather than inferred.
Where no surface is observed, the encoding reduces to UCPE's camera-only form, unifying scene geometry and camera control, including per-frame focal changes, with an auxiliary mask marking how each token is anchored.
Second, since projected appearance shows what each target location looks like but not how it moves, and stays on the target side, our \emph{surface-anchored noise} transports motion-correlated source noise into the target views, blended with the projected appearance, and shares it with the source tokens, letting corresponding observations inherit the source motion without extra parameters or per-step cost.
Together, the two components align the model's internal interactions with its generative starting state, yielding reshooting results that are spatially aligned, temporally faithful, and appearance-consistent.

Our contributions are summarized as follows:
\begin{itemize}[leftmargin=*,noitemsep,topsep=2pt]
    \item We shift video reshooting from projected guidance to direct correspondence injection: rather than projecting source observations as additional input, our framework grounds both attention and the starting state of generation in the same observed surfaces, yielding results that are spatially aligned, temporally faithful, and appearance-consistent.
    \item We propose a \emph{unified camera--geometry positional encoding} that preserves the full $\mathrm{SE}(3)$ relation between surface-anchored ray frames, unifying scene-grounded correspondence and camera control: it makes token-level correspondence explicit wherever surfaces are observed and reduces to camera-only control elsewhere.
    \item We propose \emph{surface-anchored noise}, which carries source motion into the target views and couples source and target tokens, turning the starting state into a dense, cross-view carrier of spatial, temporal, and appearance correspondence for both static and dynamic content, complementing the geometric correspondence in attention without additional parameters.
    \item Extensive experiments demonstrate that our method improves camera control and source-content preservation over state-of-the-art reshooting methods while maintaining strong temporal consistency across diverse and challenging camera trajectories, with only $3.8\%$ additional parameters.
\end{itemize}

\section{Related Work}
\label{sec:related_work}

\begin{figure*}[t]
    \centering
    \includegraphics[width=\textwidth]{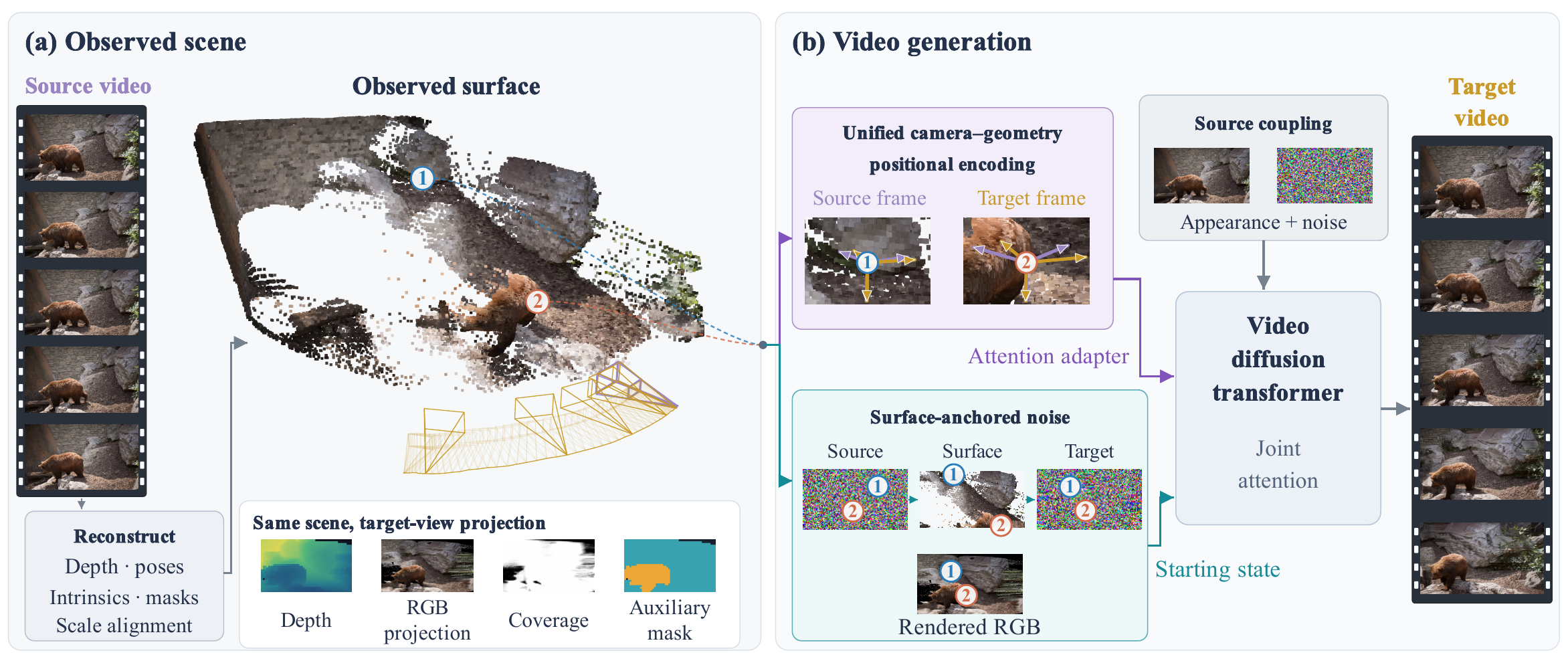}
    \vspace{-5mm}
    \caption{Overview of our method. (a) An estimate of the observed scene from the source video is projected into the target views. (b) This shared geometry drives the \textbf{unified camera--geometry positional encoding}, which relates source and target tokens within attention, as illustrated in the zoomed point-cloud views in the source frame and target frame. It also drives the \textbf{surface-anchored noise}, which, with the rendered source appearance, forms the starting state. Source--target correspondence is thus injected directly into the network. The video diffusion transformer denoises the target tokens jointly with the source tokens, which carry the corresponding source noise.}
    \label{fig:pipeline}
    \vspace{-3mm}
\end{figure*}

\subsection{Camera-Controlled Video Generation}
\label{sec:related_camera_generation}

Camera-controlled video generation conditions video diffusion models on camera poses~\cite{motionctrl,cameractrl}, and video reshooting extends such control to user-provided videos while preserving the recorded scene and its dynamics.
One line conditions the generator on the source video alone, concatenating source and target views along the frame dimension~\cite{recammaster,redirector,cameraanything}, which leaves correspondence to be learned from data and becomes difficult under extreme camera and object motion~\cite{redirector}.
Another line renders source-video geometry into the target views as guidance, from depth-lifted point clouds~\cite{trajectorycrafter,recapture,mocam} and 4D point clouds with accumulated static points~\cite{vista4d,manifold4d} to persistent 3D trajectories covering moving surfaces~\cite{holo4d}, but supplies these projected observations only as additional input, so the generator must still infer source--target correspondence.
Unlike these pipelines, our framework shifts video reshooting from projected guidance to direct correspondence injection, grounding both attention and the starting state of generation in the same observed surfaces.

\subsection{Geometric Positional Encoding}
\label{sec:related_geometric_pe}

Geometric positional encodings add viewing geometry to attention, so that token interactions depend on camera relations.
UCPE introduces relative ray encoding into pretrained video diffusion models, encoding camera information per token~\cite{gta,prope} to unify poses, intrinsics, and lens distortions~\cite{ucpe}, while other methods inject camera poses into rotary encodings~\cite{redirector,cameraanything,rerope}.
Such camera-only encodings describe how tokens observe the scene but not what they observe.
Without scene depth, URoPE projects key rays at fixed depth anchors~\cite{urope}, MeRoPE samples disparity anchors along epipolar arcs~\cite{merope}, ChronoWorld biases attention with epipolar distances~\cite{chronoworld}, and SCoPE encodes Pl\"ucker rays whose interaction vanishes for coplanar rays~\cite{scope}, yet all leave the network to determine whether a correspondence exists.
With scene depth, RayRoPE, CRePE, and PE-Field replace pixel coordinates with projected coordinates~\cite{rayrope,crepe,pefield,pefield4d}, which collapses 3D metric relations and relative viewing angles into 2D offsets.
In contrast, we propose a \emph{unified camera--geometry positional encoding} that anchors ray frames at observed surfaces, making token-level correspondence explicit and preserving the full $\mathrm{SE}(3)$ relation instead of collapsing it into 2D offsets, while reducing to camera-only conditioning where no surface is observed.

\subsection{Structured Noise for Video Generation}
\label{sec:related_structured_noise}

Structured noise injects correspondence into the stochastic input of diffusion models.
One line correlates noise over time within a video, transporting it along optical flow while preserving its distribution~\cite{hiwyn,intnoise} and using it for motion control in video diffusion~\cite{gowiththeflow,equivdm}, yet these correlations remain tied to the image plane of a single view.
Camera-controlled methods move noise across views through reprojection flow, 3D tracks, or target-view warping~\cite{cameranoise,unicamo,multidiff}, but their noise does not carry the motion of a recorded source video.
Reshooting methods start generation from target-view renders, injecting them into independent noise~\cite{manifold4d} or inverting them~\cite{dvsinverse}, and the concurrent SyncVid rasterizes persistent noise from 4D scene primitives into target views~\cite{syncvid}, yet the source video still enters as clean conditioning tokens.
In contrast, we propose \emph{surface-anchored noise}, which carries source motion into the target views and shares it with the source tokens, coupling corresponding source and target observations in the starting state and complementing our unified camera--geometry positional encoding without additional parameters.

\section{Method}
\label{sec:method}

Given a source video $\mathbf{V}^{\mathrm{src}}$ and target cameras with per-frame intrinsics and extrinsics, including focal-length changes such as zooms and dolly zooms, our method generates a video $\mathbf{V}^{\mathrm{tgt}}$ showing the same event from the requested cameras.
We adopt the Wan diffusion transformer~\cite{wan}, concatenating source and target latents along the frame dimension~\cite{recammaster}.
Following its flow matching formulation, generation integrates a learned velocity from a starting state $\mathbf{x}^{\mathrm{tgt}}_0$, normally Gaussian noise, to the clean target latent $\mathbf{x}^{\mathrm{tgt}}_1$ along $\mathbf{x}^{\mathrm{tgt}}_\sigma=\sigma\,\mathbf{x}^{\mathrm{tgt}}_0+(1-\sigma)\,\mathbf{x}^{\mathrm{tgt}}_1$, with noise level $\sigma$ decreasing from $1$ to $0$.

Both components build on one estimate of the observed scene, as illustrated in \cref{fig:pipeline}a.
We estimate per-frame depth, poses, and intrinsics from the source video with $\pi^3$~\cite{pi3} and scale this estimate to the input cameras, which share the coordinate frame of the first source camera.
SAM~3~\cite{sam3} segments moving subjects and the sky.
Static points accumulate across frames, while dynamic points stay at their own frame~\cite{vista4d}, and sky pixels, whose surface lies at infinity, are excluded from this geometry.
This shared geometry drives both the encoding, which relates any two tokens, from source or target, through their observed surfaces (\cref{sec:method_encoding}), and the noise, which turns the starting state into a dense carrier of spatial, temporal, and appearance correspondence (\cref{sec:method_init}), within the video diffusion transformer, as illustrated in \cref{fig:pipeline}b.

\subsection{Camera-Anchored Relative Ray Encoding}
\label{sec:method_prelim}

We first review relative ray encoding~\cite{ucpe}, which formulates camera conditioning as relations between the viewing rays of tokens, and refer to it as camera-anchored since the local frame of each ray is attached at its camera center.
Each token $t$ is associated with a world-space ray with origin $\mathbf{o}_t$, the center of its camera, and unit direction $\mathbf{d}_t\propto\mathbf{R}^{\mathrm{cam}}_t\mathbf{K}_t^{-1}\tilde{\mathbf{u}}_t$, where $\mathbf{R}^{\mathrm{cam}}_t$ and $\mathbf{K}_t$ are the camera-to-world rotation and intrinsics of the frame containing $t$, and $\tilde{\mathbf{u}}_t$ is the homogeneous coordinate of its pixel.
Since every frame uses its own intrinsics, focal-length changes such as zooms are expressed by the same rays.
A local frame is attached to each ray at the camera center, with $\mathbf{z}_t=\mathbf{d}_t$, $\mathbf{x}_t=\mathbf{y}^{\mathrm{cam}}_t\times\mathbf{z}_t$, and $\mathbf{y}_t=\mathbf{z}_t\times\mathbf{x}_t$, where $\mathbf{y}^{\mathrm{cam}}_t$ is the downward axis of that camera.
With $\mathbf{R}_t=[\mathbf{x}_t,\mathbf{y}_t,\mathbf{z}_t]$, the ray-to-world transform is
\begin{equation}
    \mathbf{T}_t=
    \begin{bmatrix}
        \mathbf{R}_t & \mathbf{o}_t\\
        \mathbf{0}^\top & 1
    \end{bmatrix}.
    \label{eq:ray_frame}
\end{equation}
Replicating $\mathbf{T}_t^{-1}$ across half of the feature channels and applying 2D RoPE over the pixel position within each frame to the other half~\cite{ucpe} yields a per-token operator $\mathbf{D}_t$, stacked into a block-diagonal $\mathbf{D}$, which transforms the queries, keys and values of attention~\cite{ucpe, gta},
\begin{equation}
    \mathbf{O}=\mathbf{D}\odot\mathrm{Attn}\bigl(\mathbf{D}^{\top}\odot Q,\,\mathbf{D}^{-1}\odot K,\,\mathbf{D}^{-1}\odot V\bigr),
    \label{eq:ray_attention}
\end{equation}
so that the ray part of each query--key interaction depends on the relative transform between two rays,
\begin{equation}
    \mathbf{T}_i^{-1}\mathbf{T}_j=
    \begin{bmatrix}
        \mathbf{R}_i^{\top}\mathbf{R}_j & \mathbf{R}_i^{\top}(\mathbf{o}_j-\mathbf{o}_i)\\
        \mathbf{0}^\top & 1
    \end{bmatrix}.
    \label{eq:relative_ray}
\end{equation}

This encoding describes how each token observes the scene but not what it observes: with every ray frame anchored at its camera center, \cref{eq:relative_ray} is independent of where content lies along the ray, so two tokens may observe the same surface or entirely different ones under an identical relative transform.
Since the encoding acts directly on token interactions within attention, it is a natural carrier for the observed geometry as well, which, like the camera, should be perceived by every token.

\begin{figure}[t]
    \centering
    \includegraphics[width=\linewidth,trim=0 246 37 0,clip]{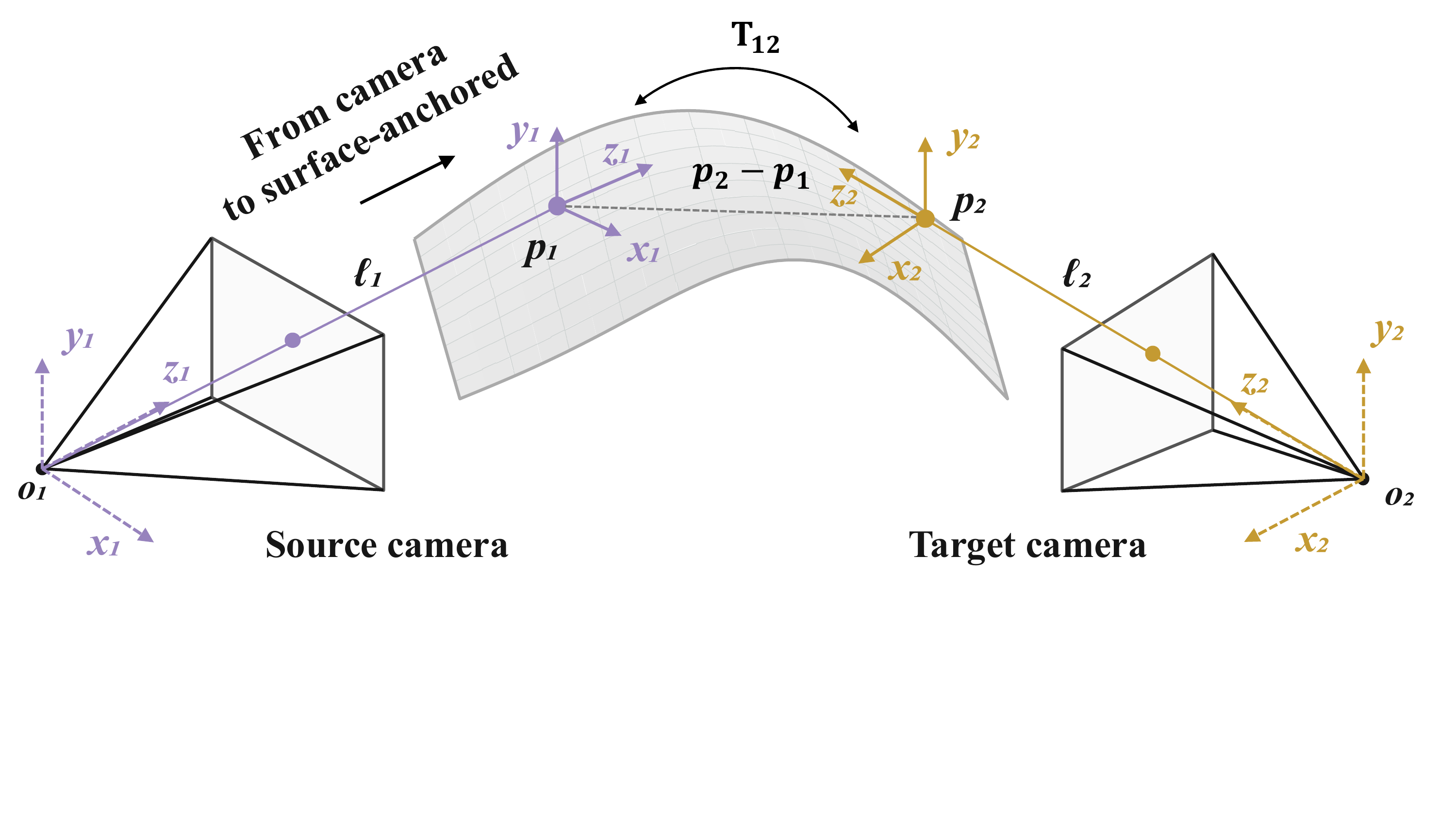}
    \vspace{-5mm}
    \caption{Unified camera--geometry positional encoding. The local ray frame of each token is moved along its viewing ray from the camera center to its observed surface point. The relative transform between a source and a target token then encodes both how they observe the scene and what they observe: its rotation describes their viewpoint change and its translation the displacement between their observed surface points, which vanishes when both observe the same point.}
    \label{fig:anchor_pe}
    \vspace{-4mm}
\end{figure}

\subsection{Unified Camera--Geometry Positional Encoding}
\label{sec:method_encoding}

To encode what each token observes, we move the origin of its local frame along the ray, from the camera center to the observed surface point wherever a surface is observed, as illustrated in \cref{fig:anchor_pe}.
Unlike the camera centers, which differ between views, this surface point is shared by every view that observes it.
The new origin is
\begin{equation}
    \mathbf{p}_t=\mathbf{o}_t+\ell_t\,\mathbf{d}_t,
    \label{eq:surface_origin}
\end{equation}
where $\ell_t$ is the distance along the ray to the surface, given by the scene estimate.
Within the encoding only, camera centers and distances are normalized by the median source depth of each scene, which leaves the relations of \cref{eq:relative_surface} unchanged, and clipped at a fixed bound to keep far background in range.
Replacing $\mathbf{o}_t$ with $\mathbf{p}_t$ in \cref{eq:ray_frame} leaves the attention mechanism of \cref{eq:ray_attention} untouched, yet enriches what it can express: the relative transform becomes
\begin{equation}
    \mathbf{T}_i^{-1}\mathbf{T}_j=
    \begin{bmatrix}
        \mathbf{R}_i^{\top}\mathbf{R}_j & \mathbf{R}_i^{\top}(\mathbf{p}_j-\mathbf{p}_i)\\
        \mathbf{0}^\top & 1
    \end{bmatrix}.
    \label{eq:relative_surface}
\end{equation}

\noindent\textbf{Properties.} In \cref{eq:relative_surface}, the rotation describes the relative viewing direction and the translation the displacement between observed surface points, which yields four properties:
\begin{enumerate}[leftmargin=*,noitemsep,topsep=2pt]
    \item \emph{Explicit correspondence.} Tokens observing the same surface point, from source or target, have zero translation while the rotation still reports their viewpoint difference, so correspondence is given by the encoding rather than inferred, without matching or additional conditioning tokens.
    \item \emph{Intra-frame geometry.} Tokens within one frame now relate through the observed scene structure, rather than sharing a camera center with zero relative translation as under \cref{eq:relative_ray}.
    \item \emph{Continuous cross-view relation.} Tokens observing different surface points, as in \cref{fig:anchor_pe}, relate through their 3D displacement and viewpoint difference, continuously rather than as a simple match.
    \item \emph{Camera-only fallback.} Tokens without an observed surface, such as those in the sky or in disoccluded regions, keep their origin at the camera center, so between such tokens \cref{eq:relative_surface} reduces to \cref{eq:relative_ray} and camera control remains stable under large viewpoint changes. Between a surface-anchored and a camera-anchored token, the transform relates a surface point to a camera center rather than expressing a correspondence, and the auxiliary mask informs attention that the two tokens are anchored differently.
\end{enumerate}
Together, these properties unify scene-grounded correspondence and camera control in one transform: its rotation carries the relative viewpoint and thus camera control, while its translation carries scene geometry and vanishes at correspondences.

\noindent\textbf{Auxiliary mask.} These properties assume a static, observed anchor, which does not always hold: distant surfaces are clipped, the sky and disoccluded regions fall back to the camera center, and a dynamic point coincides only between frames at the same scene time.
A five-channel binary mask $\mathbf{m}_t$, computed from the scene estimate and segmentation, one-hot encodes the anchor as observed surface, clipped surface, sky, or unobserved region in its first four channels and marks dynamic points in its fifth.
Its linear projection is added to the token features of the encoding branch, telling attention how each token is anchored and whether it moves, and the branch is injected through a zero-initialized parallel attention branch that leaves the token sequence unchanged.

\begin{figure}[t]
    \centering
    \includegraphics[width=\linewidth,trim=0 172 3 0,clip]{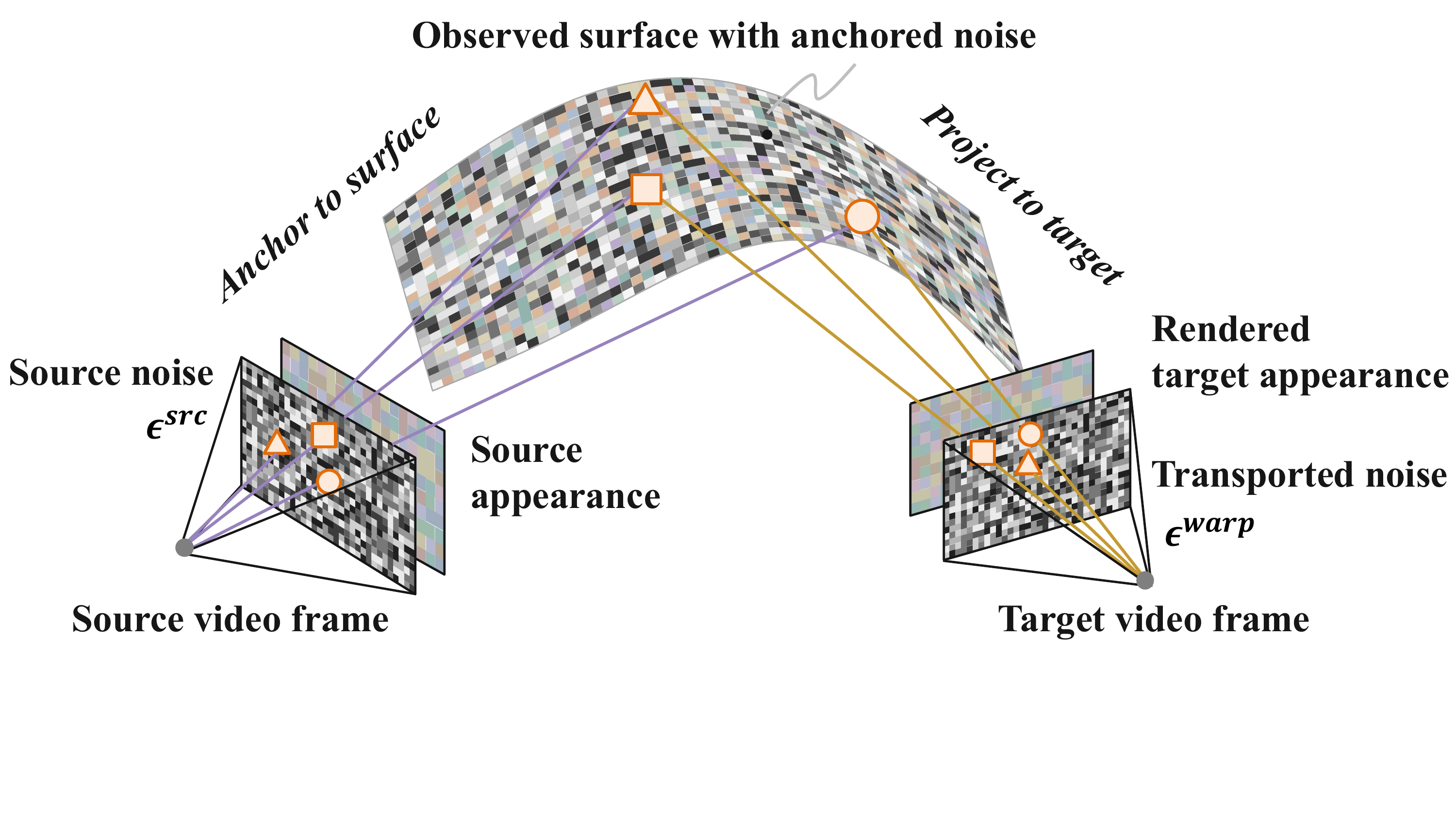}
    \vspace{-5mm}
    \caption{Surface-anchored noise. Source noise, warped along the optical flow of the source video, is anchored to the observed surface and projected into the target camera, so that each target pixel inherits the noise of the source points it observes, marked by matching shapes. The temporal correlation that encodes the source motion is thus transferred to the target view. The source appearance is rendered through the same projection and blended with the transported noise into the starting state.}
    \label{fig:anchor_noise}
    \vspace{-4mm}
\end{figure}

\subsection{Surface-Anchored Noise}
\label{sec:method_init}

The unified encoding above injects geometry and camera information into attention, yet generation would still begin from independent noise that knows nothing about the recorded event, leaving every temporal association and observed appearance to be recovered during denoising.
We therefore inject the same geometry into the starting state: we anchor the noise seeding generation to the observed surfaces and add the rendered source appearance, so that this noise becomes a dense, cross-view carrier of spatial, temporal, and appearance correspondence for static and dynamic content, without adding network parameters (\cref{fig:anchor_noise}).

\noindent\textbf{Geometry grounding.} Prior methods convey correspondence only indirectly, through rendered source appearance placed at target locations~\cite{vista4d,manifold4d}, which tells the generator what each target location looks like but not how surfaces evolve over time, and remains on the target side alone.
We propose to make the noise itself carry this correspondence.

\emph{Anchoring to surfaces.}
We first construct the source noise $\boldsymbol{\epsilon}^{\mathrm{src}}$ by warping Gaussian noise along the optical flow estimated from the source video \zc{using Go-with-the-Flow}~\cite{gowiththeflow}, so that the source motion is encoded as temporal correlation on the source pixel grid.
The key question is then how to carry this motion into the target view.
Similarly to our positional encoding, we anchor the noise to the scene: each noise value is attached to its observed 3D surface point rather than to its image location, so that attention and noise are grounded in the same surfaces.
Projecting the anchored noise into the target cameras gives each target observation the corresponding source noise.
Like prior methods, this step relies on reprojection, but it transports motion-correlated noise rather than appearance alone, reproducing the source motion as temporal correlation under the target camera and injecting source--target correspondence directly into the noise that seeds generation.

\emph{Distribution preservation.}
\zc{%
The generator was pretrained with i.i.d.\ standard Gaussian noise.
We use temporal correlations to encode motion and take standard Gaussian marginals as a design target.
We assign each anchored sample to at most one target pixel to avoid correlations from sample sharing, and use a source grid with twice the target resolution along each axis to improve coverage in magnified regions.
Let $S_u$ collect the source pixels $(f,s)$ selected at the nearest visible surface of target pixel $u$ in frame $k$. We aggregate their noise values as}
\begin{equation}
    \boldsymbol{\epsilon}^{\mathrm{warp}}_k(u)=|S_u|^{-1/2}\sum_{(f,s)\in S_u}\boldsymbol{\epsilon}^{\mathrm{src}}_{f}(s).
    \label{eq:noise_transport}
\end{equation}
\zc{%
To avoid summing temporally correlated samples, we restrict each $S_u$ to a single source frame.
For fixed scene geometry and flow, each normalized sum has a standard Gaussian marginal before latent pooling if the source noise within each frame is i.i.d.\ standard Gaussian.
Under this model, target pixels are spatially independent without accumulation because they use disjoint samples from the same source frame.
Cross-frame accumulation extends source--target noise correspondence to surfaces unseen in the current source frame.
This can introduce weak spatial correlations when pixels in the same target frame draw from different, temporally correlated source frames (see \cref{sec:supp_gaussianity}).}
Pixels without an observed surface, such as the sky and unobserved regions, take independent noise $\boldsymbol{\epsilon}^{\mathrm{iid}}_k(u)\sim\mathcal{N}(0,1)$, so that the transported noise reduces to standard generation where no surface is observed.

\emph{Correspondence strength.}
A decorrelation weight $\gamma\in[0,1]$ blends the transported noise with independent noise\zc{, with variance normalization for unit-variance inputs}~\cite{gowiththeflow},
\begin{equation}
    \boldsymbol{\epsilon}=\frac{(1-\gamma)\,\boldsymbol{\epsilon}^{\mathrm{warp}}+\gamma\,\boldsymbol{\epsilon}^{\mathrm{iid}}}{\sqrt{(1-\gamma)^2+\gamma^2}},
    \label{eq:noise_mix}
\end{equation}
so that $\gamma$ sets the strength of the correlation between target and source noise, from full correspondence at $\gamma=0$ to independent noise at $\gamma=1$.
\zc{Both temporal correlation and spatial correlation break the prior assumption of i.i.d.\ standard Gaussian noise. We therefore follow the strategy of~\cite{gowiththeflow} and sample $\gamma$ uniformly from $[0,1]$ during fine-tuning so a single model can adapt to varying strengths of temporal and spatial correlation. We select $\gamma$ for inference on validation data.}

\begin{table*}[t]
\centering
\caption{ \textbf{Comparison on the Vista4D benchmark, $110$ pairs.} Focal control indicates support for frame-varying focal lengths. $\dagger$: fixed-focal, unranked. $\Delta$Params counts the parameters added to each pretrained backbone, excluding the VAE, text encoder, and geometry frontend, and is not ranked. Blue: top four (dark to light); \textbf{best}, \underline{second}.}
\label{tab:v4d110}
\fontsize{7.5}{9}\selectfont
\setlength{\tabcolsep}{2.09pt}
\begin{tabular}{@{}lccccccccccccc@{}}
\toprule
\multirow{2}{*}{Method} & \multirow{2}{*}{Focal control} & \multicolumn{4}{c}{Camera control} & \multicolumn{3}{c}{Co-visible region} & \multicolumn{4}{c}{Video fidelity} & \multirow{2}{*}{$\Delta$Params (M)$\downarrow$} \\
\cmidrule(lr){3-6}\cmidrule(lr){7-9}\cmidrule(lr){10-13}
 & & Rot.\ ($^\circ$)$\downarrow$ & Trans.$\downarrow$ & FoV ($^\circ$)$\downarrow$ & CamMC$\downarrow$ & $m$PSNR$\uparrow$ & $m$SSIM$\uparrow$ & $m$LPIPS$\downarrow$ & FID$\downarrow$ & FVD$\downarrow$ & CLIP-V$\uparrow$ & Smooth$\uparrow$ & \\
\midrule
GEN3C~\cite{gen3c} & Variable & \cellcolor{rankFour}5.27 & \cellcolor{rankThree}0.681 & \cellcolor{rankThree}4.63 & \cellcolor{rankFour}16.47 & \cellcolor{rankFour}14.46 & \cellcolor{rankFour}0.593 & \cellcolor{rankFour}0.415 & 66.0 & 879 & 0.808 & \cellcolor{rankThree}0.9793 & 1.0 \\
TrajectoryCrafter~\cite{trajectorycrafter} & Variable & 5.87 & \cellcolor{rankFour}0.855 & 7.96 & 16.63 & 13.80 & 0.572 & 0.444 & 66.1 & \cellcolor{rankThree}864 & \cellcolor{rankFour}0.823 & \cellcolor{rankFour}0.9769 & 75.7 \\
CamCloneMaster~\cite{camclonemaster} & Variable & 9.96 & 0.969 & 6.97 & 25.96 & 13.50 & 0.564 & 0.450 & \cellcolor{rankOne}\textbf{60.5} & \cellcolor{rankOne}\textbf{812} & \cellcolor{rankOne}\textbf{0.879} & 0.9742 & 0 \\
EX-4D~\cite{ex4d} & Variable & 10.37 & 1.029 & 10.71 & 19.73 & 13.77 & 0.578 & 0.451 & 72.0 & \cellcolor{rankTwo}\underline{862} & 0.775 & 0.9725 & 23.1 \\
Vista4D~\cite{vista4d} & Variable & \cellcolor{rankTwo}\underline{2.55} & \cellcolor{rankTwo}\underline{0.532} & \cellcolor{rankTwo}\underline{4.17} & \cellcolor{rankTwo}\underline{9.10} & \cellcolor{rankTwo}\underline{17.16} & \cellcolor{rankTwo}\underline{0.649} & \cellcolor{rankTwo}\underline{0.335} & \cellcolor{rankFour}64.0 & 874 & \cellcolor{rankThree}0.831 & 0.9727 & 1071.9 \\
Manifold4D$^\dagger$~\cite{manifold4d} & Fixed & 1.54 & 0.317 & 6.51 & 3.44 & 14.64 & 0.576 & 0.412 & 62.1 & 923 & 0.816 & 0.9744 & 1051.0 \\
Holo4D~\cite{holo4d} & Variable & \cellcolor{rankThree}3.44 & 0.858 & \cellcolor{rankFour}5.08 & \cellcolor{rankThree}13.62 & \cellcolor{rankThree}14.56 & \cellcolor{rankThree}0.595 & \cellcolor{rankThree}0.402 & \cellcolor{rankThree}63.5 & 892 & 0.821 & \cellcolor{rankTwo}\underline{0.9796} & 2130.2 \\
\methodseparator
\textbf{Ours} & Variable & \cellcolor{rankOne}\textbf{1.87} & \cellcolor{rankOne}\textbf{0.488} & \cellcolor{rankOne}\textbf{3.54} & \cellcolor{rankOne}\textbf{7.96} & \cellcolor{rankOne}\textbf{18.00} & \cellcolor{rankOne}\textbf{0.694} & \cellcolor{rankOne}\textbf{0.288} & \cellcolor{rankTwo}\underline{62.3} & \cellcolor{rankFour}865 & \cellcolor{rankTwo}\underline{0.853} & \cellcolor{rankOne}\textbf{0.9809} & 536.1 \\
\bottomrule
\end{tabular}
\vspace{-3mm}
\end{table*}

\noindent\textbf{Appearance grounding.} The anchored noise carries correspondence but not appearance, so we additionally render the source appearance into the target view.
Specifically, the scene estimate is rendered into the target cameras with the same projection as the noise transport, where the nearest surface prevails at each pixel.
Regions without a rendered surface, such as those unobserved in the source, remain empty and are encoded together with the rendered content into a latent $\mathbf{r}$, whose coverage $\mathbf{c}$, the fraction of rendered pixels at each latent location, serves as a continuous mask of these holes.
Rendered appearance and noise then form one starting state,
\begin{equation}
    \mathbf{x}^{\mathrm{tgt}}_0=\boldsymbol{\alpha}\odot\mathbf{r}+(1-\boldsymbol{\alpha})\odot\boldsymbol{\epsilon},
    \label{eq:endpoint}
\end{equation}
where $\boldsymbol{\epsilon}$ is the blended noise of \cref{eq:noise_mix} and $\boldsymbol{\alpha}=\beta\mathbf{c}$ with $\beta=0.9$ follows the coverage while retaining noise in every region.
Rendered regions thus begin from their source appearance, shortening the path that generation must travel, while holes begin from noise alone.
Because the noise is never removed, appearance and correspondence coexist in every token and complement each other.

\noindent\textbf{Source coupling.} The source tokens already carry the source latent that the target renders, and we further add the source noise that the target transports, so that source and target correspond in both appearance and noise.
Specifically, $\boldsymbol{\epsilon}^{\mathrm{src}}$ is pooled to the latent resolution and replaces $\boldsymbol{\epsilon}^{\mathrm{warp}}$ in \cref{eq:noise_mix}, with its own independent noise and the same $\gamma$, giving $\mathbf{x}^{\mathrm{src}}_0$, which is added to the clean source latent $\mathbf{x}^{\mathrm{src}}_1$ at a noise level $\sigma_s$ tied to the target one $\sigma$,
\begin{equation}
    \mathbf{x}^{\mathrm{src}}_{\sigma_s}=\sigma_s\,\mathbf{x}^{\mathrm{src}}_0+(1-\sigma_s)\,\mathbf{x}^{\mathrm{src}}_1,\qquad \sigma_s=0.1\,\sigma.
    \label{eq:source_noise}
\end{equation}
Corresponding source and target tokens thus share stochastic structure in addition to their geometric relations in attention.
As both noise levels decay together, with the source ten times cleaner throughout, the source provides progressively cleaner evidence as generation resolves finer detail.

\subsection{Training and Inference}
\label{sec:method_training}

\noindent\textbf{Training.} For each training pair, we sample $\gamma\sim\mathcal{U}[0,1]$ and a noise level $\sigma$, construct $\mathbf{x}^{\mathrm{tgt}}_0$ and $\mathbf{x}^{\mathrm{src}}_{\sigma_s}$, and train the transformer $\mathbf{v}_\theta$ with the flow matching objective
\begin{equation}
    \mathcal{L}=\mathbb{E}\Bigl[w(\sigma)\bigl\|\mathbf{v}_\theta(\mathbf{x}^{\mathrm{tgt}}_\sigma,\mathbf{x}^{\mathrm{src}}_{\sigma_s},\mathcal{C})-(\mathbf{x}^{\mathrm{tgt}}_0-\mathbf{x}^{\mathrm{tgt}}_1)\bigr\|_2^2\Bigr],
    \label{eq:loss}
\end{equation}
where $\mathcal{C}$ collects the prompt, the timesteps, the positional encoding and the auxiliary mask, and $w(\sigma)$ is the timestep weighting of the base model.
Only target tokens are supervised.

\noindent\textbf{Inference.} At test time, all geometry is estimated from the source video alone.
Starting from $\mathbf{x}^{\mathrm{tgt}}_0$, we integrate the learned velocity from $\sigma=1$ to $\sigma=0$, rebuilding $\mathbf{x}^{\mathrm{src}}_{\sigma_s}$ with the same source noise at each step and updating only the target tokens, and decode the final latents with the VAE.

\section{Experiments}
\label{sec:experiments}

\subsection{Experimental Setup}
\label{sec:exp_setup}

\noindent\textbf{Implementation.} We fine-tune Wan2.1-T2V-14B~\cite{wan} for $10{,}000$ steps on MultiCamVideo~\cite{recammaster}, Syn4D~\cite{syn4d}, MultiCamWarp~\cite{depthdirector}, and OpenVidHD~\cite{openvid}, using reconstructed or available ground-truth geometry.
Our main model uses $20$ sampling steps without classifier-free guidance. Controlled comparisons and ablations use Wan2.1-$1.3$B.
Training and sampling details are in the supplement.

\noindent\textbf{Baselines.} We compare with released video-reshooting methods~\cite{recammaster,camclonemaster,trajectorycrafter,ex4d,gen3c,vista4d,holo4d,manifold4d}, retaining their native geometry frontends and sampling settings under common benchmark-specific scoring protocols.
Controlled comparisons under matched settings separately isolate the method design itself.

\noindent\textbf{Benchmarks.} We evaluate state-of-the-art performance on the public Vista4D~\cite{vista4d} and iPhone~\cite{dycheck} benchmarks, and construct additional benchmarks to challenge joint pose--focal-length control on DAVIS~\cite{davis2017} and camera motion beyond source coverage.
Construction details are in the supplement.

\noindent\textbf{Metrics.} Camera errors use a common $\pi^3$-based~\cite{pi3} pipeline for $14$B models and ViPE~\cite{vipe} for $1.3$B comparisons, reporting rotation, translation, FoV, and, where tabulated, CamMC~\cite{ucpe}.
We measure PSNR, SSIM~\cite{ssim}, and LPIPS~\cite{lpips} against target recordings or rendered source content, prefixing co-visible metrics with $m$. iPhone additionally reports full-frame quality and RAFT~\cite{raft} flow EPE.
Video fidelity uses FID~\cite{fid}, FVD~\cite{fvd}, CLIP-V~\cite{clip,vista4d}, and VBench~\cite{vbench} scores.
Evaluation protocols are detailed in the supplement.

\subsection{Quantitative Comparison}
\label{sec:exp_quant}

We compare released models on public and newly constructed benchmarks, then compare method designs under matched training and evaluation.

\noindent\textbf{Vista4D benchmark.} On this public benchmark~\cite{vista4d}, our method leads all camera-control and co-visible reconstruction metrics among methods supporting frame-varying focal lengths (\cref{tab:v4d110}).
These gains require only a $3.8\%$ parameter increase over the pretrained backbone, approximately half the added parameters of Vista4D~\cite{vista4d} and one quarter those of Holo4D~\cite{holo4d}.
It also achieves the best motion smoothness and second-best FID and CLIP-V.
Fixed-focal methods simplify control by sharing intrinsics across frames.
With target intrinsics held fixed only at inference, our unchanged model achieves rotation, translation, and FoV errors of $1.53^\circ/0.344/6.17^\circ$, versus Manifold4D's~\cite{manifold4d} $1.54^\circ/0.317/6.51^\circ$, providing comparable extrinsic control and lower FoV error.

\noindent\textbf{iPhone benchmark.} Synchronized target recordings~\cite{dycheck} provide a direct reference for evaluating appearance and structure under viewpoint changes.
Our method achieves the best results across all six co-visible and full-frame image-quality metrics (\cref{tab:iphone}), indicating stronger preservation of the recorded content under the requested views.
While Manifold4D achieves lower flow EPE, using the same VGGT-$\Omega$ reconstruction backbone~\cite{wang2026vggtomega} reduces our EPE to $0.966$, approaching its $0.908$.

\begin{figure*}[t]
    \centering
    \includegraphics[width=\textwidth]{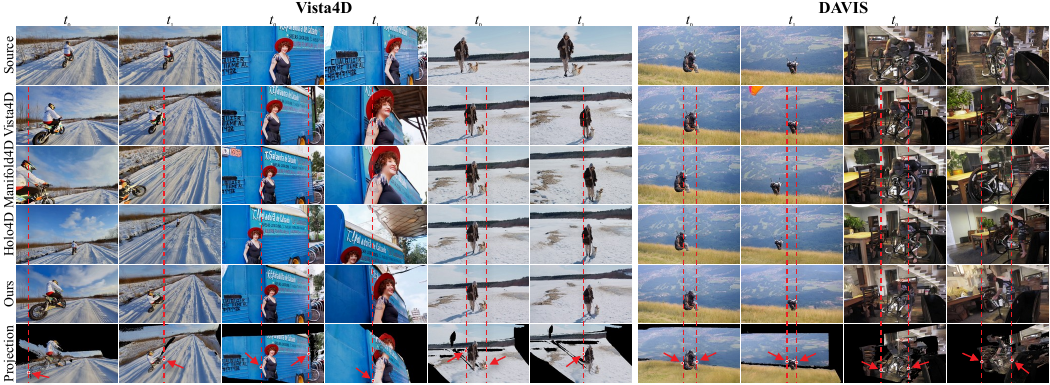}
    \caption{\textbf{Qualitative comparisons on Vista4D (left) and DAVIS (right).} Red vertical lines extend the horizontal positions of marked points in the source projections across methods for alignment comparison. $t_0$ and $t_1$ denote frames 24 and 48, the middle and last frames of each 49-frame video, showing results midway through and at the end of the camera motion. Best viewed zoomed in for details.}
    \label{fig:vista_davis_qualitative}
    \label{fig:vista_qualitative}
    \label{fig:davis_qualitative}
    \vspace{-3mm}
\end{figure*}

\begin{table}[t]
\centering
{
\caption{ \textbf{iPhone benchmark, five scenes with ground-truth target views.} All predictions are resampled to $480\times832$. Blue: top three (dark to light); \textbf{best}, \underline{second}.}
\label{tab:iphone}
\fontsize{7.5}{9}\selectfont
\setlength{\tabcolsep}{1pt}
\resizebox{\columnwidth}{!}{%
\begin{tabular}{@{}lccccccc@{}}
\toprule
& \multicolumn{3}{c}{Co-visible region} & \multicolumn{3}{c}{Full frame} & Motion \\
\cmidrule(lr){2-4}\cmidrule(lr){5-7}\cmidrule(lr){8-8}
Method & $m$PSNR$\uparrow$ & $m$SSIM$\uparrow$ & $m$LPIPS$\downarrow$ & PSNR$\uparrow$ & SSIM$\uparrow$ & LPIPS$\downarrow$ & EPE$\downarrow$ \\
\midrule
GEN3C~\cite{gen3c} & 12.38 & 0.512 & 0.575 & 11.86 & 0.369 & 0.632 & 4.298 \\
TrajectoryCrafter~\cite{trajectorycrafter} & 10.64 & 0.493 & 0.647 & 10.26 & 0.339 & 0.696 & 4.649 \\
ReCamMaster~\cite{recammaster} & 10.12 & 0.481 & 0.658 & 10.31 & 0.330 & 0.704 & 2.817 \\
EX-4D~\cite{ex4d} & 11.68 & 0.508 & 0.635 & 11.22 & 0.366 & 0.697 & 10.225 \\
Vista4D~\cite{vista4d} & 12.96 & 0.506 & 0.506 & 12.62 & 0.364 & \cellcolor{rankThree}0.542 & \cellcolor{rankTwo}\underline{1.175} \\
Manifold4D~\cite{manifold4d} & \cellcolor{rankTwo}\underline{15.04} & \cellcolor{rankTwo}\underline{0.532} & \cellcolor{rankTwo}\underline{0.400} & \cellcolor{rankTwo}\underline{14.45} & \cellcolor{rankTwo}\underline{0.392} & \cellcolor{rankTwo}\underline{0.463} & \cellcolor{rankOne}\textbf{0.908} \\
Holo4D~\cite{holo4d} & \cellcolor{rankThree}13.53 & \cellcolor{rankThree}0.530 & \cellcolor{rankThree}0.493 & \cellcolor{rankThree}12.92 & \cellcolor{rankThree}0.382 & 0.545 & 1.555 \\
\methodseparator
\textbf{Ours} & \cellcolor{rankOne}\textbf{15.33} & \cellcolor{rankOne}\textbf{0.548} & \cellcolor{rankOne}\textbf{0.387} & \cellcolor{rankOne}\textbf{14.82} & \cellcolor{rankOne}\textbf{0.413} & \cellcolor{rankOne}\textbf{0.433} & \cellcolor{rankThree}1.397 \\
\bottomrule
\end{tabular}}
}
\par\medskip

    \centering
    \includegraphics[width=\linewidth]{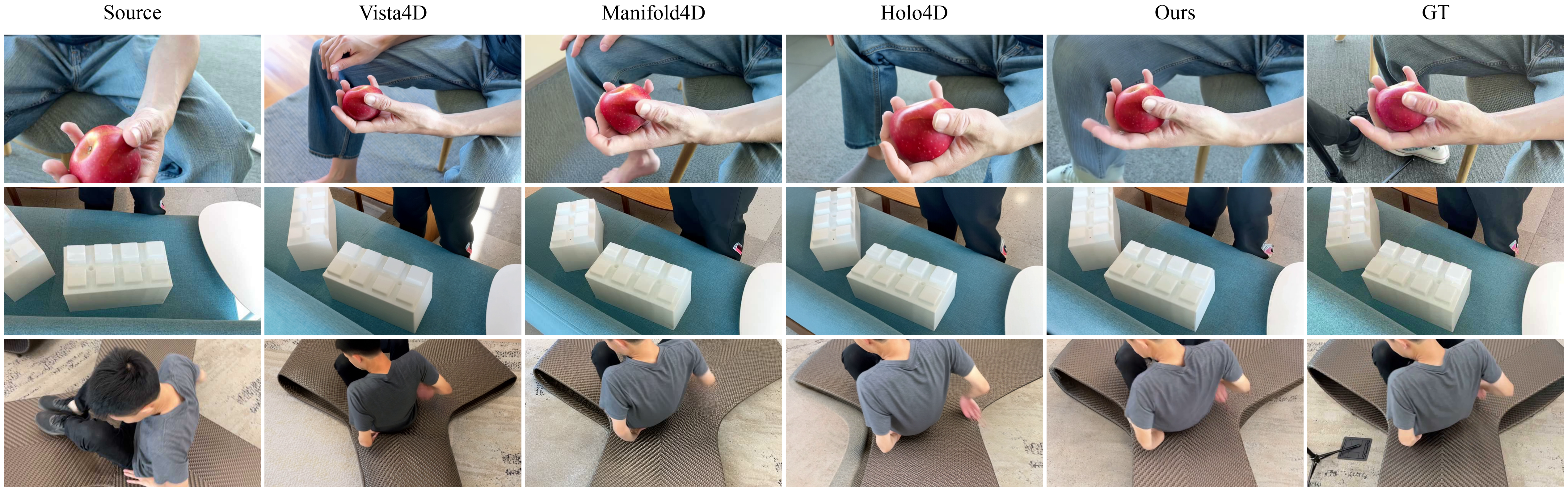}
    \captionof{figure}{\textbf{Qualitative examples on the iPhone benchmark.} GT denotes synchronized target-view ground truth. Best viewed zoomed in for details.}
    \label{fig:iphone_qualitative}

\vspace{-3mm}
\end{table}

\noindent\textbf{DAVIS benchmark.} We construct a new benchmark from DAVIS videos~\cite{davis2017} to challenge camera control with complex trajectories and independent or coupled focal-length changes.
Orbits, zooms, and dolly zooms jointly challenge perspective, subject scale, and source visibility.
Among methods supporting frame-varying intrinsics, our method leads all camera-control and co-visible reconstruction metrics, while achieving the strongest background consistency, motion smoothness, and flicker suppression (\cref{tab:dzoom}).

These joint gains are consistent with explicit surface correspondence in attention, complemented by correspondence and appearance evidence in the generative starting state.

\begin{table}[t]
\centering
\caption{ \textbf{DAVIS benchmark, $126$ pairs.} Intr. denotes vertical FoV error, and $m$PSNR uses co-visible source renderings. BC, Smooth, and Flicker are VBench~\cite{vbench} background consistency, motion smoothness, and temporal flickering scores. $\dagger$: fixed-focal, unranked. Blue: top three (dark to light); \textbf{best}, \underline{second}.}
\label{tab:dzoom}
\fontsize{7.5}{9}\selectfont
\setlength{\tabcolsep}{1pt}
\resizebox{\columnwidth}{!}{%
\begin{tabular}{lccccccc}
\toprule
 & \multicolumn{3}{c}{Camera control} & Co-visible & \multicolumn{3}{c}{Temporal consistency} \\
\cmidrule(lr){2-4}\cmidrule(lr){5-5}\cmidrule(lr){6-8}
Method & Rot. ($^\circ$)$\downarrow$ & Trans.$\downarrow$ & Intr. ($^\circ$)$\downarrow$ & $m$PSNR$\uparrow$ & BC$\uparrow$ & Smooth$\uparrow$ & Flicker$\uparrow$ \\
\midrule
GEN3C~\cite{gen3c} & 4.14 & 0.745 & 3.49 & 16.37 & 0.9043 & 0.9763 & 0.9404 \\
TrajectoryCrafter~\cite{trajectorycrafter} & 3.09 & 0.781 & 4.74 & \cellcolor{rankThree}17.23 & \cellcolor{rankThree}0.9220 & \cellcolor{rankTwo}\underline{0.9775} & 0.9410 \\
ReCamMaster$^\dagger$~\cite{recammaster} & 4.92 & 0.651 & 5.36 & 14.37 & 0.9320 & 0.9859 & 0.9595 \\
EX-4D~\cite{ex4d} & 7.52 & 1.518 & 11.17 & 16.88 & 0.9105 & 0.9763 & \cellcolor{rankTwo}\underline{0.9423} \\
Vista4D~\cite{vista4d} & \cellcolor{rankTwo}\underline{1.55} & \cellcolor{rankTwo}\underline{0.567} & \cellcolor{rankTwo}\underline{2.37} & \cellcolor{rankTwo}\underline{18.75} & \cellcolor{rankTwo}\underline{0.9225} & 0.9707 & 0.9324 \\
Manifold4D$^\dagger$~\cite{manifold4d} & 1.74 & 0.315 & 5.34 & 14.75 & 0.9102 & 0.9754 & 0.9431 \\
Holo4D~\cite{holo4d} & \cellcolor{rankThree}2.05 & \cellcolor{rankThree}0.677 & \cellcolor{rankThree}3.11 & 16.89 & 0.9210 & \cellcolor{rankThree}0.9771 & \cellcolor{rankThree}0.9415 \\
\methodseparator
\textbf{Ours} & \cellcolor{rankOne}\textbf{1.23} & \cellcolor{rankOne}\textbf{0.556} & \cellcolor{rankOne}\textbf{2.09} & \cellcolor{rankOne}\textbf{20.35} & \cellcolor{rankOne}\textbf{0.9268} & \cellcolor{rankOne}\textbf{0.9810} & \cellcolor{rankOne}\textbf{0.9465} \\
\bottomrule
\end{tabular}}
\end{table}

\noindent\textbf{Controlled comparison under matched settings.} To compare methods as fairly as possible, we use the same pretrained backbone, training dataset and sample order, training steps, batch size, and optimization settings.
We also match inference inputs, sampling settings, preprocessing, and evaluation protocols, while preserving each method's design and method-specific architecture.
On Vista4D's fixed-intrinsics subset (\cref{tab:ctrl13b_v4d}), our method achieves the best camera control and co-visible reconstruction.
Detailed settings are provided in the supplement.

\begin{table}[t]
\centering
\caption{\textbf{Controlled $1.3$B comparison on the fixed-intrinsics Vista4D subset}, $29$ pairs. TF denotes temporal flickering (higher is better). Blue: top four (dark to light); \textbf{best}, \underline{second}.}
\label{tab:ctrl13b_v4d}
\fontsize{7}{8.5}\selectfont
\setlength{\tabcolsep}{1.2pt}
\resizebox{\columnwidth}{!}{%
\begin{tabular}{@{}lcccccccc@{}}
\toprule
& \multicolumn{4}{c}{Camera control} & \multicolumn{3}{c}{Co-visible region} & Fidelity \\
\cmidrule(lr){2-5}\cmidrule(lr){6-8}\cmidrule(lr){9-9}
Method & Rot.\ ($^\circ$/f)$\downarrow$ & Trans.$\downarrow$ & FoV ($^\circ$)$\downarrow$ & CamMC$\downarrow$ & $m$PSNR$\uparrow$ & $m$SSIM$\uparrow$ & $m$LPIPS$\downarrow$ & TF$\uparrow$ \\
\midrule
ReCamMaster~\cite{recammaster} & 19.69 & 26.08 & 11.66 & 37.33 & 12.64 & 0.550 & 0.4795 & \cellcolor{rankOne}\textbf{0.9501} \\
Vista4D~\cite{vista4d} & \cellcolor{rankTwo}\underline{3.83} & \cellcolor{rankTwo}\underline{5.41} & \cellcolor{rankThree}2.86 & \cellcolor{rankTwo}\underline{7.78} & \cellcolor{rankThree}16.16 & \cellcolor{rankThree}0.648 & \cellcolor{rankThree}0.3259 & \cellcolor{rankThree}0.9368 \\
Manifold4D~\cite{manifold4d} & \cellcolor{rankThree}5.83 & \cellcolor{rankThree}8.72 & \cellcolor{rankTwo}\underline{2.59} & \cellcolor{rankThree}11.72 & \cellcolor{rankTwo}\underline{17.77} & \cellcolor{rankTwo}\underline{0.694} & \cellcolor{rankTwo}\underline{0.2812} & 0.9315 \\
Holo4D~\cite{holo4d} & \cellcolor{rankFour}12.48 & \cellcolor{rankFour}17.59 & \cellcolor{rankFour}6.60 & \cellcolor{rankFour}25.08 & \cellcolor{rankFour}14.12 & \cellcolor{rankFour}0.592 & \cellcolor{rankFour}0.4099 & \cellcolor{rankTwo}\underline{0.9429} \\
\methodseparator
\textbf{Ours} & \cellcolor{rankOne}\textbf{3.64} & \cellcolor{rankOne}\textbf{5.19} & \cellcolor{rankOne}\textbf{1.65} & \cellcolor{rankOne}\textbf{7.24} & \cellcolor{rankOne}\textbf{17.86} & \cellcolor{rankOne}\textbf{0.707} & \cellcolor{rankOne}\textbf{0.2806} & \cellcolor{rankFour}0.9335 \\
\bottomrule
\end{tabular}%
}
\vspace{-3mm}
\end{table}

\subsection{Qualitative Comparison}
\label{sec:exp_qual}

Figures~\ref{fig:vista_davis_qualitative} and~\ref{fig:iphone_qualitative} show that our method better follows requested viewpoints and subject scales while preserving source appearance and local structure.
These gains are consistent with surface correspondence in attention, complemented by surface-anchored noise and rendered appearance at initialization.
Due to space limitations, qualitative comparisons for camera control beyond source coverage (\cref{sec:exp_bigrot}) are provided in the supplement.

\subsection{Ablation Study}
\label{sec:exp_ablation}

Under the same training and evaluation settings, we ablate correspondence injection in attention and in the generative starting state (\cref{tab:ablation_v4d}).
Surface anchoring improves camera control and co-visible reconstruction beyond camera-only rays~\cite{ucpe}. Anchored noise and rendered appearance further improve both, with the complete configuration leading all camera and reconstruction metrics within A--F.
The auxiliary mask distinguishes surface-anchored tokens from camera-only fallback, improving control with a reconstruction tradeoff.
Although adapter-only training improves Vista4D camera accuracy, full fine-tuning gives better MultiCamVideo translation accuracy, CamMC, and target-view fidelity, so we retain it as our default, with the full comparison in the supplement.

\begin{table}[t]
\centering
\caption{\textbf{Cumulative ablation on Vista4D, $29$ pairs.} Each $+$ adds a component. Arrows show changes from the preceding row within A--F (blue: improvement; red: degradation). The separated row trains only the adapter.}
\label{tab:ablation_v4d}
\label{tab:ablation}
\fontsize{8}{10}\selectfont
\setlength{\tabcolsep}{1pt}
\renewcommand{\arraystretch}{1.15}
\resizebox{\columnwidth}{!}{%
\begin{tabular}{@{}lcccccc@{}}
\toprule
 & \multicolumn{3}{c}{Camera control} & \multicolumn{3}{c}{Co-visible region} \\
\cmidrule(lr){2-4}\cmidrule(lr){5-7}
Variant & Rot.$\downarrow$ & Trans.$\downarrow$ & CamMC$\downarrow$ & $m$PSNR$\uparrow$ & $m$SSIM$\uparrow$ & $m$LPIPS$\downarrow$ \\
\midrule
A: Additive~\cite{recammaster} & 20.14 & 25.63 & 36.91 & 12.60 & 0.5488 & 0.4875 \\
B: Rays~\cite{ucpe} & 11.80\textsuperscript{\fontsize{5.5}{6}\selectfont\textcolor{blue}{$\downarrow\,8.34$}} & 21.40\textsuperscript{\fontsize{5.5}{6}\selectfont\textcolor{blue}{$\downarrow\,4.22$}} & 27.10\textsuperscript{\fontsize{5.5}{6}\selectfont\textcolor{blue}{$\downarrow\,9.80$}} & 12.96\textsuperscript{\fontsize{5.5}{6}\selectfont\textcolor{blue}{$\uparrow\,0.36$}} & 0.5578\textsuperscript{\fontsize{5.5}{6}\selectfont\textcolor{blue}{$\uparrow\,0.0090$}} & 0.4709\textsuperscript{\fontsize{5.5}{6}\selectfont\textcolor{blue}{$\downarrow\,0.0165$}} \\
C: $+$ surface & 9.26\textsuperscript{\fontsize{5.5}{6}\selectfont\textcolor{blue}{$\downarrow\,2.54$}} & 14.35\textsuperscript{\fontsize{5.5}{6}\selectfont\textcolor{blue}{$\downarrow\,7.05$}} & 19.57\textsuperscript{\fontsize{5.5}{6}\selectfont\textcolor{blue}{$\downarrow\,7.53$}} & 14.91\textsuperscript{\fontsize{5.5}{6}\selectfont\textcolor{blue}{$\uparrow\,1.95$}} & 0.6025\textsuperscript{\fontsize{5.5}{6}\selectfont\textcolor{blue}{$\uparrow\,0.0447$}} & 0.3742\textsuperscript{\fontsize{5.5}{6}\selectfont\textcolor{blue}{$\downarrow\,0.0967$}} \\
D: $+$ mask & 8.05\textsuperscript{\fontsize{5.5}{6}\selectfont\textcolor{blue}{$\downarrow\,1.21$}} & 13.67\textsuperscript{\fontsize{5.5}{6}\selectfont\textcolor{blue}{$\downarrow\,0.68$}} & 17.90\textsuperscript{\fontsize{5.5}{6}\selectfont\textcolor{blue}{$\downarrow\,1.67$}} & 14.39\textsuperscript{\fontsize{5.5}{6}\selectfont\textcolor{red}{$\downarrow\,0.52$}} & 0.5893\textsuperscript{\fontsize{5.5}{6}\selectfont\textcolor{red}{$\downarrow\,0.0132$}} & 0.3920\textsuperscript{\fontsize{5.5}{6}\selectfont\textcolor{red}{$\uparrow\,0.0178$}} \\
E: $+$ noise & 5.50\textsuperscript{\fontsize{5.5}{6}\selectfont\textcolor{blue}{$\downarrow\,2.55$}} & 8.34\textsuperscript{\fontsize{5.5}{6}\selectfont\textcolor{blue}{$\downarrow\,5.33$}} & 11.66\textsuperscript{\fontsize{5.5}{6}\selectfont\textcolor{blue}{$\downarrow\,6.25$}} & 15.63\textsuperscript{\fontsize{5.5}{6}\selectfont\textcolor{blue}{$\uparrow\,1.23$}} & 0.6299\textsuperscript{\fontsize{5.5}{6}\selectfont\textcolor{blue}{$\uparrow\,0.0406$}} & 0.3478\textsuperscript{\fontsize{5.5}{6}\selectfont\textcolor{blue}{$\downarrow\,0.0442$}} \\
F: $+$ appearance & 3.64\textsuperscript{\fontsize{5.5}{6}\selectfont\textcolor{blue}{$\downarrow\,1.86$}} & 5.19\textsuperscript{\fontsize{5.5}{6}\selectfont\textcolor{blue}{$\downarrow\,3.16$}} & 7.24\textsuperscript{\fontsize{5.5}{6}\selectfont\textcolor{blue}{$\downarrow\,4.42$}} & 17.86\textsuperscript{\fontsize{5.5}{6}\selectfont\textcolor{blue}{$\uparrow\,2.24$}} & 0.7068\textsuperscript{\fontsize{5.5}{6}\selectfont\textcolor{blue}{$\uparrow\,0.0769$}} & 0.2806\textsuperscript{\fontsize{5.5}{6}\selectfont\textcolor{blue}{$\downarrow\,0.0672$}} \\
\midrule
\multicolumn{7}{l}{\textit{Training scope (configuration F)}} \\
F, adapter-only & 3.41 & 4.60 & 6.78 & 18.15 & 0.7045 & 0.2650 \\
\bottomrule
\end{tabular}}
\vspace{-3mm}
\end{table}

\subsection{Camera Control Beyond Source Coverage}
\label{sec:exp_bigrot}

To stress camera control beyond observed content, we construct a challenging benchmark with large rotations and wide-baseline motion.
It includes sustained intervals with completely empty source projections, requiring camera control without projected appearance guidance, alongside partially covered orbits and translations.
Our method leads all reported camera-control and co-visible reconstruction metrics (\cref{tab:bigrot_o20}).
These results are consistent with our unified encoding retaining camera conditioning where surface observations disappear, while exploiting correspondence wherever source content remains visible.

\begin{table}[t]
\centering
\caption{\textbf{Camera control beyond source coverage, $151$ pairs from $41$ clips.} Trajectories include sustained zero-coverage rotations and partially covered orbits/translations. Co-visible metrics use source renderings, and rotation error is in degrees per frame. Blue: top three (dark to light); \textbf{best}, \underline{second}.}

\label{tab:bigrot_o20}
\fontsize{7.5}{9}\selectfont
\setlength{\tabcolsep}{1.5pt}
\resizebox{\columnwidth}{!}{%
\begin{tabular}{@{}lccccccc@{}}
\toprule
& \multicolumn{4}{c}{Camera control} & \multicolumn{3}{c}{Co-visible region} \\
\cmidrule(lr){2-5}\cmidrule(lr){6-8}
Method & Rot.\ ($^\circ$/f)$\downarrow$ & Trans.$\downarrow$ & FoV ($^\circ$)$\downarrow$ & CamMC$\downarrow$ & $m$PSNR$\uparrow$ & $m$SSIM$\uparrow$ & $m$LPIPS$\downarrow$ \\
\midrule
Vista4D~\cite{vista4d} & 8.45 & \cellcolor{rankTwo}\underline{0.539} & \cellcolor{rankTwo}\underline{2.16} & \cellcolor{rankThree}12.69 & \cellcolor{rankTwo}\underline{17.24} & \cellcolor{rankTwo}\underline{0.675} & \cellcolor{rankTwo}\underline{0.328} \\
Manifold4D~\cite{manifold4d} & \cellcolor{rankThree}8.13 & \cellcolor{rankThree}0.570 & \cellcolor{rankThree}2.19 & \cellcolor{rankTwo}\underline{11.99} & \cellcolor{rankThree}16.60 & \cellcolor{rankThree}0.657 & \cellcolor{rankThree}0.342 \\
Holo4D~\cite{holo4d} & \cellcolor{rankTwo}\underline{7.94} & 0.794 & 2.58 & 15.34 & 15.69 & 0.649 & 0.362 \\
\methodseparator
\textbf{Ours} & \cellcolor{rankOne}\textbf{4.85} & \cellcolor{rankOne}\textbf{0.509} & \cellcolor{rankOne}\textbf{1.79} & \cellcolor{rankOne}\textbf{8.87} & \cellcolor{rankOne}\textbf{19.92} & \cellcolor{rankOne}\textbf{0.765} & \cellcolor{rankOne}\textbf{0.250} \\
\bottomrule
\end{tabular}%
}
\vspace{-3mm}
\end{table}

\section{Conclusion}
\label{sec:conclusion}

We presented a new paradigm for video reshooting that anchors source--target correspondence to observed surfaces and injects it directly into both attention and the starting state of generation, rather than conveying it as projected guidance.
The unified camera--geometry positional encoding preserves the full $\mathrm{SE}(3)$ relation between tokens while reducing to camera-only control where no surface is observed, and surface-anchored noise, with the rendered source appearance, turns the starting state into a dense, cross-view carrier of spatial, temporal, and appearance correspondence.
Derived from the same observed surfaces, the two components align the model's internal interactions with its starting state, yielding reshooting that is spatially aligned, temporally faithful, and appearance-consistent.
Extensive experiments demonstrate that our method improves camera control and source-content preservation over state-of-the-art reshooting methods while maintaining strong temporal consistency across diverse and challenging camera trajectories, with only $3.8\%$ additional parameters.

{
    \small
    \bibliographystyle{ieeenat_fullname}
    \bibliography{main}
}

\clearpage
\hypersetup{hypertexnames=false}
\appendix
\maketitlesupplementary
\setcounter{figure}{0}
\renewcommand{\thefigure}{S\arabic{figure}}
\renewcommand{\theHfigure}{supp.\arabic{figure}}
\setcounter{table}{0}
\renewcommand{\thetable}{S\arabic{table}}
\renewcommand{\theHtable}{supp.\arabic{table}}

\noindent\textbf{Supplementary overview.}
The supplement is organized in five parts.
\begin{itemize}[leftmargin=*,noitemsep,topsep=2pt]
    \item \emph{Method details:} network architecture (\cref{sec:supp_pe}, \cref{fig:supp_network_architecture}), surface-anchored noise with transport ablations and Gaussianity analysis (\cref{sec:supp_noise}), and training and inference (\cref{sec:supp_training}).
    \item \emph{Benchmarks and evaluation:} DAVIS benchmark construction (\cref{sec:supp_davis}), camera control beyond source coverage with qualitative results and a challenge case (\cref{sec:supp_bigrot}, \cref{fig:supp_bigrot_orbits,fig:supp_bigrot}), and evaluation protocols (\cref{sec:supp_evaluation}).
    \item \emph{Full results:} full results on Vista4D (\cref{sec:supp_v4d_fidelity}), including full video fidelity (\cref{tab:v4d110_fidelity}), camera control across pose estimators (\cref{tab:v4d110_camera_estimators}), and native trajectories (\cref{tab:v4d110_native}), as well as ablation results on MultiCamVideo (\cref{sec:supp_ablation_metrics}, \cref{tab:ablation_mcv_summary}).
    \item \emph{Additional experiments:} adapter-only training at the $14$B scale (\cref{sec:supp_adapter14b}, \cref{tab:supp_adapter14b_o20}), large camera motion with varying intrinsics (\cref{sec:supp_large_motion_zoom}, \cref{tab:supp_large_motion_zoom}, \cref{fig:supp_large_motion_zoom_a,fig:supp_large_motion_zoom_b,fig:supp_large_motion_zoom_c}), and image-to-video reshooting (\cref{sec:supp_i2v}, \cref{tab:supp_i2v_fsff,tab:supp_i2v_native}).
    \item \emph{Applications:} bullet-time reshooting (\cref{sec:supp_bullet_time}, \cref{fig:supp_bullet_time}) and artistic camera movement (\cref{sec:supp_artistic_camera}, \cref{fig:supp_artistic_camera}).
\end{itemize}

\section{Network Architecture and Injection}
\label{sec:supp_pe}

\begin{figure*}[t]
    \centering
    \includegraphics[width=\textwidth]{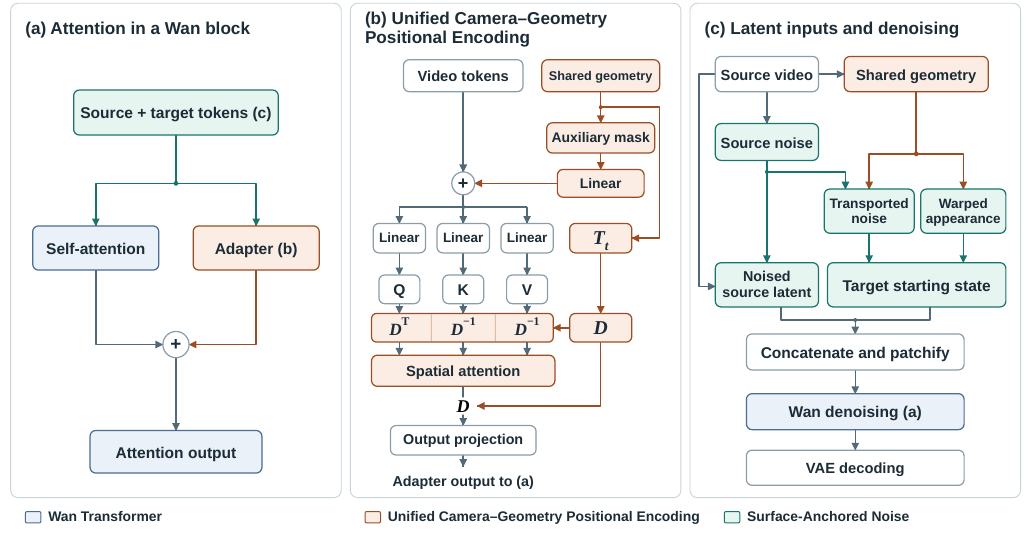}
    \caption{\textbf{Network architecture.}
    (a) Each Wan Transformer block sums the outputs of self-attention and the spatial attention adapter.
    (b) Shared geometry anchors the ray frames and supplies the auxiliary mask. The projected mask is added to the token features before the query, key, and value projections. The positional operator in \cref{eq:ray_attention} acts on these projections and on the attention output.
    (c) Transported noise and warped appearance form the target starting state. The target latent and the source latent with paired noise are concatenated along time and patchified for denoising.}
    \label{fig:supp_network_architecture}
\end{figure*}

\noindent\textbf{Spatial attention adapter.} The encoding is applied in a spatial attention adapter that runs in parallel with self-attention in every transformer block, as shown in \cref{fig:supp_network_architecture}(a,b).
The adapter has 20 heads for the 14B model (six for the 1.3B model), and its output projection is zero-initialized so that training starts from the base model.
Relative transforms are computed in single precision, since half precision introduces errors of order $10^{-3}$ that directly perturb the attention logits.

\noindent\textbf{Conditioning injection.} In the spatial attention adapter, we add a linear embedding of the auxiliary mask to each token before computing queries, keys, and values.
The positional operator derived from the geometry-anchored ray frames acts on these projections and on the attention output (\cref{fig:supp_network_architecture}(a,b)).
We initialize the target latent by blending encoded warped appearance with a mixture of transported and independent Gaussian noise, weighted by rendering coverage.
At each denoising step, we noise the source latent at the corresponding source timestep, concatenate it with the current target latent along the temporal axis, and patchify the pair into a single token sequence (\cref{fig:supp_network_architecture}(c)).
The sampler updates only the target latent.

\noindent\textbf{Geometry preparation.} Reconstruction uses the Pi3X checkpoint of $\pi^3$~\cite{pi3}, and adopts SAM~3~\cite{sam3} to segment dynamic objects and sky regions using keyword prompts. During training, reconstruction takes the dataset cameras as conditioning where available, and synthetic data with ground-truth depth use it directly, with motion masks taken from the dataset or derived from the depth. During inference, Pi3X reconstructs the source video from its frames.
The up-to-scale reconstruction is aligned to the input cameras by the least-squares factor $s=\arg\min_s\sum_i\|s\,\hat{\mathbf{t}}_i-\mathbf{t}_i\|^2$, where $\hat{\mathbf{t}}_i$ and $\mathbf{t}_i$ are the camera centers of the $i$-th source frame in the reconstruction and in the input cameras, respectively, both expressed relative to the first source frame.
Since the sky lies effectively at infinity, standard point reprojection would require assigning it an arbitrary finite depth.
We therefore map source sky observations onto a sphere of viewing directions and identify sky in the target view by direction alone, making the mapping invariant to camera translation.
We apply this label only where no surface is rendered, and keep the corresponding ray origins at the target camera center.

\section{Surface-Anchored Noise: Implementation and Evaluation}
\label{sec:supp_noise}

\noindent\textbf{Pipeline.} The latent inputs and denoising path are shown in \cref{fig:supp_network_architecture}(c).
Source noise is generated at $1920\times3328$ and average-pooled to $480\times832$, with rescaling for unit variance under independent inputs.
The noise is anchored to the shared geometry of \cref{sec:supp_pe}, with one 3D point per noise sample. Depth is resampled by nearest neighbor to avoid floating points at depth discontinuities and intrinsics are rescaled per axis.
Points are projected onto a $240\times416$ target grid with a relative depth test of $2\%$ before aggregation.
The source noise in \cref{eq:source_noise} is the same $480\times832$ noise pooled to the latent grid. For monocular training data whose source view contains holes, the noise at hole pixels is replaced by independent samples from a standard Gaussian distribution.

Each retained source sample contributes to a single target pixel, and all samples within an aggregate receive equal weight.
We use a source noise grid with twice the target resolution along each axis to improve reprojection coverage in magnified regions, so fewer target pixels need to draw fresh independent noise.
The transported noise is reduced to the $60\times104$ latent grid by average pooling rescaled for unit variance under independent inputs.

\subsection{Gaussianity}
\label{sec:supp_gaussianity}

The i.i.d.\ standard Gaussian noise used in pretraining motivates targeting a standard Gaussian marginal at each pixel before latent pooling.
For the analysis, we fix the estimated flow and scene geometry and model the noise samples within each source frame as i.i.d.\ $\mathcal{N}(0,1)$, following the per-frame noise model of Go-with-the-Flow~\cite{gowiththeflow}.
The geometry and projection determine the aggregation sets $S_u$ independently of the noise draws.
Each nonempty $S_u$ contains samples from one source frame, so under this model their sum is Gaussian with mean zero and variance $|S_u|$. Scaling the sum by $|S_u|^{-1/2}$ as in \cref{eq:noise_transport} gives a standard Gaussian marginal at $u$ before latent pooling.
Pixels with $S_u=\emptyset$, including isolated holes in magnified regions, receive fresh independent standard Gaussian noise and carry no correspondence.
Without accumulation, all aggregates in a target frame draw from the same source frame and each source sample contributes to at most one target pixel. The disjoint sample sets yield spatial independence under the model before latent pooling.

Cross-frame accumulation extends source--target noise correspondence to surfaces unseen in the current source frame.
A target pixel can then draw from a different source frame $f\neq k$. The same marginal argument applies under the model because each $S_u$ still draws from a single source frame.
Within a target frame, even disjoint aggregates can be weakly correlated when they draw from different, temporally correlated source frames.
To avoid near-duplicate samples, we skip surfaces already visible in frame $k$ or in the frame adjacent to $f$ in the direction of $k$. With these safeguards, the measured correlation between neighboring pixels was at most $0.010$.

For each latent frame and channel, we compute the Kolmogorov--Smirnov (KS) statistic $D$, the maximum absolute difference between the empirical cumulative distribution of noise values across spatial positions and the cumulative distribution of $\mathcal{N}(0,1)$.
With eight paired seeds for each of six Vista4D FSFF and six DAVIS videos, we average over channels, frames, and seeds within each video, then average across videos.
The mean KS statistic $D$ is $0.0108$ for Go-with-the-Flow source noise and $0.0120$ for unmixed transported target noise ($\gamma=0$), indicating that both empirical distributions of latent values are close to standard normal.

Following Go-with-the-Flow~\cite{gowiththeflow}, we fine-tune the generator on mixtures of correlated and independent noise. We sample the mixing weight $\gamma$ in \cref{eq:noise_mix} uniformly from $[0,1]$, from fully transported noise at $\gamma=0$ to independent noise at $\gamma=1$. This lets one model adapt to varying strengths of the temporal correlations that encode motion and the weak spatial correlations introduced by accumulation.

\section{Training and Inference Details}
\label{sec:supp_training}

\noindent\textbf{Data and optimization.} We train on MultiCamVideo, Syn4D, MultiCamWarp, and OpenVidHD with sampling proportions $20/30/25/25\%$, using $49$-frame clips at $480\times832$ (H$\times$W).
The $14$B DiT and added modules are fine-tuned for $10{,}000$ steps with AdamW (constant learning rate $2\times10^{-5}$, weight decay $0.01$, $\beta=(0.9,0.999)$) and gradient clipping at $1$.
Training uses BF16 and ZeRO-2 on $8$ H200 GPUs with sequence-parallel $2$ and $8$ gradient accumulation steps, yielding an effective global batch size of $32$.
The VAE and text encoder remain frozen.
For the first $7{,}000$ steps, each conditioning input is dropped with probability $0.1$, with a $0.05$ probability of dropping all conditions. The remaining $3{,}000$ steps disable conditioning dropout.

\noindent\textbf{Sampling.} Our $14$B results use the $10{,}000$-step checkpoint and $20$ Euler flow-matching steps without classifier-free guidance.
We use $\beta=0.9$ and $\sigma_s=0.1\sigma$ as in the main method.
Training samples $\gamma\sim\mathcal{U}[0,1]$, and we set $\gamma=0.75$ for inference based on validation.

\noindent\textbf{Controlled 1.3B models.} In the controlled $1.3$B comparisons, all methods start from the same pretrained Wan2.1-T2V-1.3B backbone and use the same MultiCamVideo training split and ordered sequence of $32{,}000$ samples.
They use full fine-tuning for $4{,}000$ steps with a global batch size of $8$, a learning rate of $2\times10^{-5}$, and $81$-frame training clips at $480\times832$ resolution.
Inference uses common source inputs, target cameras, prompts, and seeds, with $50$ sampling steps and text guidance $5$.
Under these matched settings, Vista4D~\cite{vista4d} requires $1.5\times$ longer token sequences, since it adds rendered point-cloud tokens to every attention layer, and its training and inference take about $1.5\times$ and $1.7\times$ as long as ours, respectively.

\section{DAVIS Benchmark Construction}
\label{sec:supp_davis}

\noindent\textbf{Source videos.} We construct the benchmark from public DAVIS videos containing people, animals, and vehicles.
We exclude sequences shorter than $49$ frames, sequences without semantic annotations, videos already included in the Vista4D benchmark, and sequences rejected by an ORB-based motion screen, leaving $103$ candidates.
For each candidate, we extract the central $49$ consecutive frames and obtain source cameras, depth, and dynamic masks using Pi3X and SAM~3 at $720\times1280$ resolution (H$\times$W).

\noindent\textbf{Source screening.} We retain source videos with a moderate proportion of dynamic content, a typical field of view, limited source camera motion, and a nearly constant focal length, so that the viewpoint and focal-length changes are driven by the requested target trajectories rather than by the source camera.
All $42$ candidates satisfying these criteria are retained.

\noindent\textbf{Target trajectories.} We define $14$ source-relative camera trajectories across five families: orbital motion without additional focal modulation, focal-length variation alone, combined axial translation and focal-length variation, dolly zoom, and combined orbital motion and focal-length variation.
Orbit angles are $30^\circ$ or $60^\circ$ in magnitude, axial displacements reach one estimated subject depth, and focal-length multipliers range from two-thirds to two.
Focal lengths are interpolated logarithmically, and the prescribed temporal profiles are linear, cosine ease-in/ease-out, or an excursion followed by a return.
Dolly-zoom trajectories couple axial displacement and focal length to maintain the estimated subject scale while changing background perspective.
The camera paths therefore cover both independent and coupled changes in extrinsics and intrinsics.

\noindent\textbf{Assignment and coverage.} We randomly assign three trajectories from distinct families to each source video, including at least one trajectory with increasing focal length.
Every trajectory is assigned to nine videos, producing $126$ video--camera pairs.
The prescribed relative perturbations comprise $18$ pairs with extrinsic changes alone, $27$ with intrinsic changes alone, and $81$ with joint changes.
The benchmark specification records source sequence IDs, frame indices, target cameras, and trajectory assignments.

\noindent\textbf{Rendered references.} We render reconstructed source observations into the target cameras, accumulating static observations across frames while keeping dynamic observations at their corresponding scene time.
These renders provide reference content for co-visible evaluation.
As the target camera paths have no captured target-view videos, the rendered references assess consistency with observed source content rather than reconstruction against a captured target view.

\section{Camera Control Beyond Source Coverage}
\label{sec:supp_bigrot}

\subsection{Benchmark Construction}
\label{sec:supp_bigrot_construction}

This benchmark evaluates camera control when the requested views extend beyond the content observed in the source video, including sustained intervals with no or only partial projected source guidance.
We use source videos from the Vista4D benchmark with their released reconstructions and dynamic masks, and replace the original target cameras with multiple trajectories, including $90^\circ$ and $180^\circ$ pans, $90^\circ$ subject-centered orbits, backward and upward translations of one subject depth, and sideways translations of $1.5$ subject depths.
Temporal profiles include linear progression, cosine ease-in/ease-out, and outward motion followed by a hold and return, and target intrinsics are inherited from the source.
The pans rotate the camera away from the source viewing direction while keeping its optical center at the source camera and can leave consecutive target frames with no projected source content, while the orbits and translations retain only limited overlap with the source views.
These trajectories therefore stress-test whether each method can follow the requested cameras without relying on projected appearance.
The final benchmark contains $151$ pairs from $41$ source clips, comprising $22$ pure rotations, $54$ orbits, and $75$ translations, with $49$ frames per pair.

\subsection{Qualitative Results and Challenge Case}
\label{sec:supp_bigrot_qualitative}

\begin{figure*}[t]
\centering
\includegraphics[width=\textwidth]{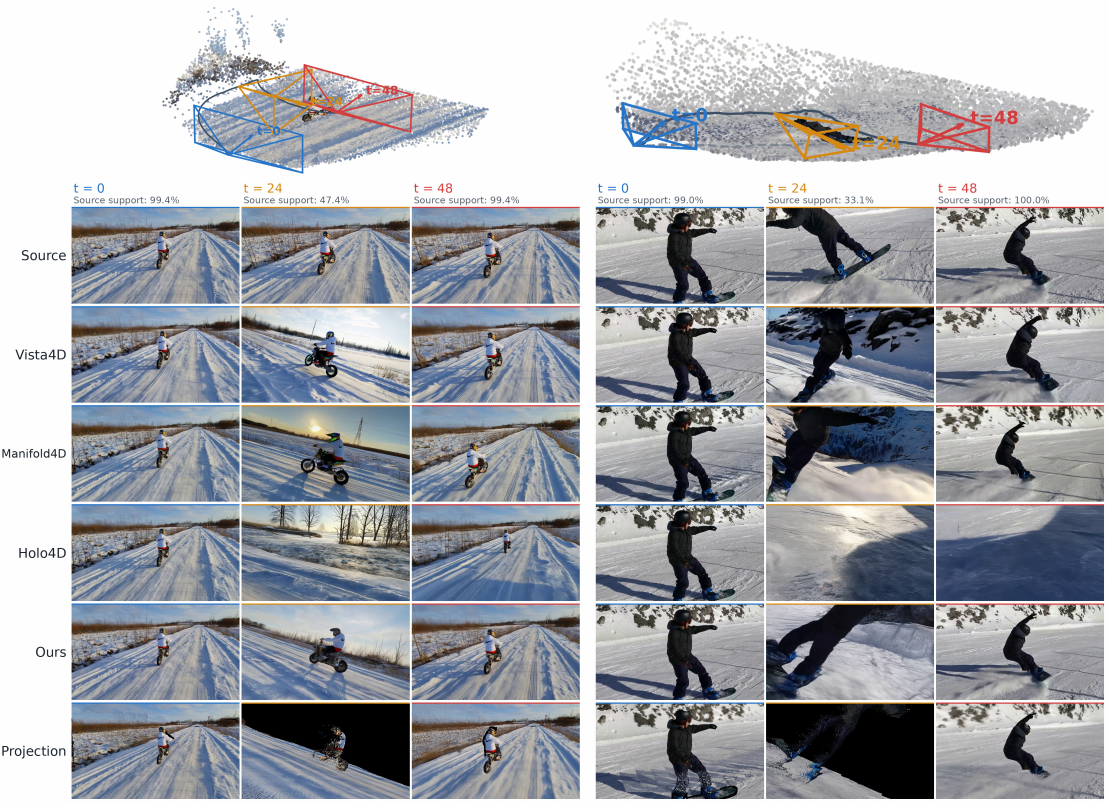}
\caption{\textbf{Out-and-back orbits with partial source coverage.} Our method follows the turn and return, while competing outputs deviate in orientation or displacement.}
\label{fig:supp_bigrot_orbits}
\end{figure*}

\begin{figure*}[t]
\centering
\begin{minipage}[t]{0.49\textwidth}
\centering
{\footnotesize\textbf{(a) Rotation beyond source coverage}\par}
\resizebox{\linewidth}{!}{%
  \includegraphics[trim=0bp 0bp 497.28bp 0bp,clip]{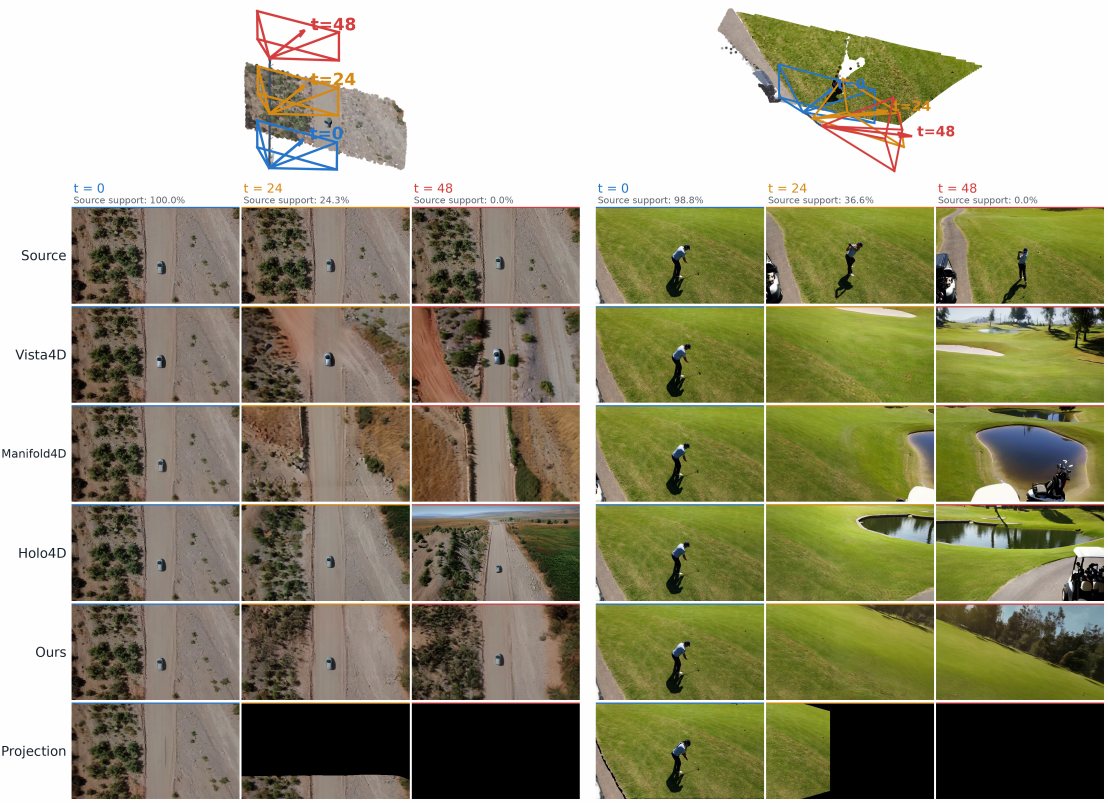}%
  \includegraphics[trim=285.72bp 0bp 0bp 0bp,clip]{figs/bigrot-success-01.pdf}%
}
\end{minipage}\hfill
\begin{minipage}[t]{0.49\textwidth}
\centering
{\footnotesize\textbf{(b) Challenge case under extreme rotation}\par}
\includegraphics[width=\linewidth]{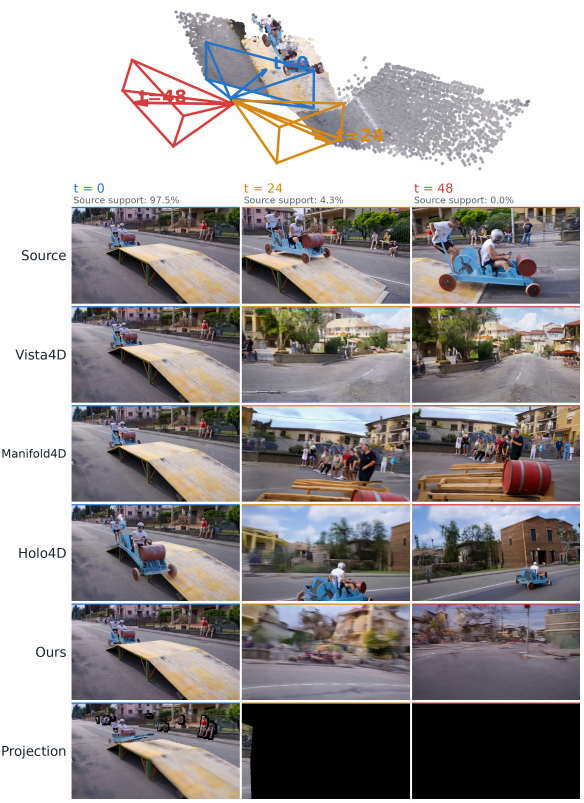}
\end{minipage}
\caption{\textbf{Camera rotation beyond source coverage.} (a) Our method maintains camera control as source coverage vanishes. (b) Under extreme rotation, our method stays closest to the requested rotation among the compared methods.}
\label{fig:supp_bigrot}
\end{figure*}

\noindent\textbf{Control beyond observed regions.} \cref{fig:supp_bigrot_orbits} and \cref{fig:supp_bigrot}(a) compare out-and-back orbits and rotation as source-projection support becomes partial or vanishes.
Our method maintains camera control in these unobserved regions, where the unified positional encoding retains camera-based coordinates when surface anchors are unavailable, whereas competing outputs can drift in orientation or displacement.
All displayed results use our main model and belong to the same $151$ pairs as the main evaluation.

\noindent\textbf{Challenge case under extreme rotation.} \cref{fig:supp_bigrot}(b) shows a requested trajectory accumulating $223.7^\circ$ of rotation, including a $180^\circ$ source-relative pan.
Our method stays closest to the requested rotation, whereas the compared methods drift substantially from the requested camera path.

\section{Evaluation Protocols}
\label{sec:supp_evaluation}

\noindent\textbf{Compared models.} Each released baseline retains its released inference pipeline, geometry frontend where applicable, and method-specific sampling settings, and its predictions are scored under a common protocol within each benchmark.
Controlled $1.3$B comparisons instead match the training data and sample sequence, backbone, optimization settings, training budget, inference inputs and resolutions, preprocessing, and scoring protocol (\cref{sec:supp_training}).
Since the shared training data lack focal-length variation, these comparisons use Vista4D's $29$ fixed-intrinsics pairs.

\noindent\textbf{Frames and resolution.} The main benchmark comparisons score $49$ effective frames per clip.
Our method generates $480\times832$ videos, a higher resolution than the latest methods Vista4D~\cite{vista4d}, Holo4D~\cite{holo4d}, and Manifold4D~\cite{manifold4d}, and outputs are mapped to a common frame for comparison.
Following Vista4D, predictions on the Vista4D benchmark are mapped back to its unified $384\times672$ frame (H$\times$W), using the $49$ original frame indices for methods that output more frames.
In the main-text comparison (\cref{tab:v4d110}), FID, FVD, and CLIP-V follow the Holo4D~\cite{holo4d} protocol, which further resizes the frames to $288\times512$.
The co-visible metrics and Smooth are evaluated on the Vista4D grid.
Relative to our $480\times832$ outputs, the $288\times512$ grid discards $63\%$ of the pixels in each frame.
We therefore additionally evaluate video fidelity following Vista4D, feeding the $384\times672$ frames directly into each metric's preprocessing (\cref{tab:v4d110_fidelity}).
This keeps video fidelity consistent with the $384\times672$ frame used by the other Vista4D evaluations and preserves more of the generated detail.
The DAVIS and beyond-source-coverage benchmarks follow the same protocol as the main-text Vista4D comparison.

\noindent\textbf{Camera-control metrics.} For each method and pair in the released-model comparisons, Pi3X jointly reconstructs the $49$ source and $49$ generated frames, and alignment uses only source cameras.
Rot. is the mean geodesic rotation error in degrees, Trans. is the mean aligned camera-center L2 error in source-reconstruction units, and FoV is the mean absolute vertical field-of-view error of the generated frames in degrees, computed independently of the alignment.
CamMC~\cite{ucpe} sums Frobenius distances between first-frame-relative $3\times4$ poses, independently normalizing each trajectory by its maximum translation.
The $1.3$B comparisons use ViPE, and translation and CamMC include only translating pairs ($29$ Vista4D and $70/100$ MultiCamVideo pairs).
Scores are averaged within each pair and then equally across pairs, except CamMC's within-pair temporal sum.

\noindent\textbf{Content-fidelity metrics.} On Vista4D, DAVIS, and the beyond-source-coverage benchmark, which lack target recordings, co-visible PSNR/SSIM/LPIPS compare against the official source reconstruction rendered at the requested cameras, and the beyond-source-coverage benchmark additionally uses a fixed crop and source-projection masks.
Frames with empty masks are excluded from these metrics, so they do not assess fully uncovered regions.
On iPhone, whose five scenes are apple, block, paper-windmill, spin, and teddy~\cite{dycheck}, predictions are compared with synchronized target recordings.
Full-frame scores use the entire frame, while $m$PSNR/$m$SSIM/$m$LPIPS use the intersection of valid and co-visible masks.
The first-frame LiDAR depth provides metric-scale alignment, but target RGB is not used to reconstruct source geometry.
RAFT-large~\cite{raft} flow EPE is the mean L2 difference between generated-video and target-video flows over adjacent frames, and scores are averaged equally across the five scenes.

\noindent\textbf{Video-fidelity metrics.} FID~\cite{fid} and FVD~\cite{fvd} use the source videos as references.
FID, FVD, and CLIP-V use the Inception-V3, I3D, and OpenCLIP preprocessing, respectively.
CLIP-V compares generated frames to the corresponding source frames.
VBench~\cite{vbench} uses $49$ frames at $384\times672$ and $16$ fps, and the main text reports its motion smoothness (Smooth).

\noindent\textbf{Ranking of fixed-focal methods.} When the requested trajectory changes the focal length, the fixed-focal methods Manifold4D, ReCamMaster, and SCoPE use a single focal length throughout the clip and follow only the camera pose.
Since a focal change and a camera translation along the optical axis produce similar image changes, methods that realize the requested zoom face a harder pose estimation problem.
Fixed-focal methods avoid this problem and can therefore obtain lower rotation and translation errors, while their FoV errors are large because they do not change the focal length.
Their camera scores are thus not comparable with those of variable-focal methods, so in variable-focal comparisons we display them with a dagger but exclude them from all rankings.
Fixed-focal methods are ranked normally in fixed-intrinsics comparisons and in the beyond-source-coverage benchmark, where no additional zoom is imposed.

\noindent\textbf{Additional evaluations.} Beyond the metrics in the main text, we evaluate two further aspects on the $110$ Vista4D FSFF pairs, with results in the next section (\cref{sec:supp_v4d_fidelity}).
First, we extend video fidelity to $13$ metrics.
CLIP-T compares generated frames to the prompt, and CLIP-F compares adjacent generated frames.
VBench additionally measures imaging quality (IQ), aesthetic quality (AQ), subject consistency (SC), background consistency (BC), and temporal flicker.
Q-Align scores quality and aesthetics on frames $0$, $15$, $30$, and $45$ of the same clips.
Second, we rescore camera control with different pose estimators.
In the joint protocols, Pi3X, Pi3~\cite{pi3}, and VGGT-$\Omega$~\cite{wang2026vggtomega} each reconstruct the $49$ source frames together with the $49$ generated frames, and only the source cameras fit the alignment, as described above.
The generated-only protocol follows Holo4D~\cite{holo4d} and applies VGGT-$\Omega$ to the generated frames alone.
For ATE and translational relative pose error (RPE-T), we match the trajectory scale to the requested trajectory and align the first pose.
Rotational relative pose error (RPE-R) is measured between adjacent frames. We additionally report vertical FoV error as defined above.

\section{Full Results on Vista4D}
\label{sec:supp_v4d_fidelity}
This section completes the Vista4D comparison in \cref{tab:v4d110}.
All results reuse the same $49$-frame predictions and official source videos as the main text, with the metrics defined in \cref{sec:supp_evaluation}.

\subsection{Full Video Fidelity}
\label{sec:supp_v4d_fsff_corrected}
\Cref{tab:v4d110_fidelity} reports all $13$ video-fidelity metrics under the Vista4D protocol, including the four metrics of \cref{tab:v4d110}.
Among methods supporting frame-varying focal lengths, our method has the best motion smoothness and the second-best FID, FVD, and CLIP-V.
Across the $13$ metrics, it ranks first or second on FID, FVD, CLIP-V, BC, motion smoothness, and temporal flicker, and outperforms the latest methods Vista4D and Holo4D on all six.
CamCloneMaster scores higher on several fidelity metrics, but its rotation error is $9.96^\circ$, compared with $1.87^\circ$ for our method (\cref{tab:v4d110}).

\begin{table*}[t]
\centering
\caption{\textbf{Full video fidelity on Vista4D ($110$ FSFF pairs).} All metrics follow the Vista4D protocol (\cref{sec:supp_evaluation}). $\dagger$: fixed-focal, unranked. Blue: top four (dark to light), \textbf{best}, \underline{second}.}
\label{tab:v4d110_fidelity}
\fontsize{8}{10}\selectfont
\setlength{\tabcolsep}{2.9pt}
\begin{tabular}{@{}lccccccccccccc@{}}
\toprule
  & \multicolumn{2}{c}{Fr\'echet} & \multicolumn{3}{c}{CLIP} & \multicolumn{6}{c}{VBench} & \multicolumn{2}{c}{Q-Align} \\
\cmidrule(lr){2-3} \cmidrule(lr){4-6} \cmidrule(lr){7-12} \cmidrule(lr){13-14}
Method & FID$\downarrow$ & FVD$\downarrow$ & T$\uparrow$ & F$\uparrow$ & V$\uparrow$ & IQ$\uparrow$ & AQ$\uparrow$ & SC$\uparrow$ & BC$\uparrow$ & Smooth$\uparrow$ & Flicker$\uparrow$ & Qual.$\uparrow$ & Aesth.$\uparrow$ \\
\midrule
GEN3C~\cite{gen3c} & 67.1 & 902 & 0.329 & 0.949 & 0.804 & 0.6206 & 0.5022 & 0.8651 & 0.8971 & \cellcolor{rankThree}0.9793 & 0.9297 & 3.855 & 2.974 \\
TrajectoryCrafter~\cite{trajectorycrafter} & 66.9 & \cellcolor{rankThree}894 & 0.334 & \cellcolor{rankFour}0.963 & \cellcolor{rankFour}0.820 & \cellcolor{rankFour}0.6562 & 0.5286 & 0.8738 & \cellcolor{rankFour}0.9078 & \cellcolor{rankFour}0.9769 & \cellcolor{rankFour}0.9333 & \cellcolor{rankFour}4.031 & 3.039 \\
CamCloneMaster~\cite{camclonemaster} & \cellcolor{rankOne}\textbf{60.8} & \cellcolor{rankOne}\textbf{837} & \cellcolor{rankTwo}\underline{0.353} & \cellcolor{rankOne}\textbf{0.972} & \cellcolor{rankOne}\textbf{0.877} & \cellcolor{rankThree}0.6727 & \cellcolor{rankOne}\textbf{0.5567} & \cellcolor{rankOne}\textbf{0.8913} & \cellcolor{rankOne}\textbf{0.9241} & 0.9742 & \cellcolor{rankOne}\textbf{0.9453} & \cellcolor{rankThree}4.123 & \cellcolor{rankTwo}\underline{3.167} \\
EX-4D~\cite{ex4d} & 72.6 & \cellcolor{rankFour}896 & 0.320 & 0.954 & 0.765 & 0.6279 & 0.4869 & 0.8355 & 0.8948 & 0.9725 & \cellcolor{rankThree}0.9358 & 3.883 & 2.929 \\
Vista4D~\cite{vista4d} & \cellcolor{rankFour}65.4 & 901 & \cellcolor{rankOne}\textbf{0.360} & \cellcolor{rankThree}0.964 & \cellcolor{rankThree}0.823 & \cellcolor{rankOne}\textbf{0.7149} & \cellcolor{rankTwo}\underline{0.5565} & \cellcolor{rankTwo}\underline{0.8861} & \cellcolor{rankThree}0.9097 & 0.9727 & 0.9239 & \cellcolor{rankOne}\textbf{4.480} & \cellcolor{rankOne}\textbf{3.365} \\
Manifold4D$^\dagger$~\cite{manifold4d} & 62.8 & 949 & 0.352 & 0.956 & 0.810 & 0.7006 & 0.5476 & 0.8737 & 0.8878 & 0.9744 & 0.9252 & 4.275 & 3.267 \\
Holo4D~\cite{holo4d} & \cellcolor{rankThree}64.2 & 912 & \cellcolor{rankThree}0.352 & \cellcolor{rankTwo}\underline{0.965} & 0.813 & \cellcolor{rankTwo}\underline{0.6781} & \cellcolor{rankFour}0.5353 & \cellcolor{rankThree}0.8837 & 0.9070 & \cellcolor{rankTwo}\underline{0.9796} & 0.9324 & \cellcolor{rankTwo}\underline{4.189} & \cellcolor{rankThree}3.086 \\
\methodseparator
\textbf{Ours} & \cellcolor{rankTwo}\underline{62.9} & \cellcolor{rankTwo}\underline{891} & \cellcolor{rankFour}0.339 & 0.962 & \cellcolor{rankTwo}\underline{0.850} & 0.6461 & \cellcolor{rankThree}0.5380 & \cellcolor{rankFour}0.8765 & \cellcolor{rankTwo}\underline{0.9140} & \cellcolor{rankOne}\textbf{0.9809} & \cellcolor{rankTwo}\underline{0.9370} & 3.954 & \cellcolor{rankFour}3.044 \\
\bottomrule
\end{tabular}
\end{table*}

\subsection{Camera Control Across Pose Estimators}
\label{sec:supp_camera_estimators}
We rescore the predictions of Vista4D, Manifold4D, Holo4D, and our method on the $110$ FSFF pairs in \cref{tab:v4d110}, using the joint protocols (\cref{tab:v4d110_camera_estimators}(a)) and the generated-only protocol (\cref{tab:v4d110_camera_estimators}(b)) described in \cref{sec:supp_evaluation}.
Among methods supporting frame-varying focal lengths, our method achieves the lowest rotation, translation, FoV, and CamMC errors under all three joint estimators, and the lowest ATE, RPE-T, RPE-R, and FoV errors under the generated-only protocol.

\begin{table*}[!t]
\centering
\caption{\textbf{Camera control across pose estimators on Vista4D ($110$ FSFF pairs).} (a) Joint reconstruction of the source and generated videos. (b) VGGT-$\Omega$ on the generated video only. $\dagger$: fixed-focal, unranked. \textbf{Best} and \underline{second} among methods supporting frame-varying focal lengths.}
\label{tab:v4d110_camera_estimators}
\fontsize{7.8}{9.5}\selectfont
\setlength{\tabcolsep}{1.5pt}
\begin{tabular*}{\textwidth}{@{\extracolsep{\fill}}l*{12}{c}@{}}
\toprule
\multicolumn{13}{@{}l}{\textbf{(a) Joint reconstruction of source and generated videos}} \\
\addlinespace[2pt]
\multirow{2}{*}{Method} & \multicolumn{4}{c}{Pi3X} & \multicolumn{4}{c}{Pi3} & \multicolumn{4}{c}{VGGT-$\Omega$} \\
\cmidrule(lr){2-5}\cmidrule(lr){6-9}\cmidrule(lr){10-13}
 & Rot. ($^\circ$)$\downarrow$ & Trans.$\downarrow$ & FoV ($^\circ$)$\downarrow$ & CamMC$\downarrow$ & Rot. ($^\circ$)$\downarrow$ & Trans.$\downarrow$ & FoV ($^\circ$)$\downarrow$ & CamMC$\downarrow$ & Rot. ($^\circ$)$\downarrow$ & Trans.$\downarrow$ & FoV ($^\circ$)$\downarrow$ & CamMC$\downarrow$ \\
\midrule
Vista4D~\cite{vista4d} & \underline{2.55} & \underline{0.532} & \underline{4.17} & \underline{9.103} & \underline{2.27} & \underline{0.425} & \underline{3.46} & \underline{7.198} & \underline{2.35} & \underline{0.804} & \underline{3.55} & \underline{6.798} \\
Manifold4D$^\dagger$~\cite{manifold4d} & 1.54 & 0.317 & 6.51 & 3.437 & 1.51 & 0.295 & 6.45 & 3.736 & 1.29 & 0.661 & 6.77 & 2.200 \\
Holo4D~\cite{holo4d} & 3.44 & 0.858 & 5.08 & 13.615 & 3.25 & 0.759 & 4.36 & 12.191 & 3.22 & 0.911 & 4.67 & 11.633 \\
\methodseparator
\textbf{Ours} & \textbf{1.87} & \textbf{0.488} & \textbf{3.54} & \textbf{7.959} & \textbf{1.59} & \textbf{0.335} & \textbf{2.28} & \textbf{4.934} & \textbf{1.68} & \textbf{0.629} & \textbf{2.92} & \textbf{5.419} \\
\bottomrule
\end{tabular*}
\par\smallskip
\begin{tabular*}{0.72\textwidth}{@{\extracolsep{\fill}}lcccc@{}}
\toprule
\multicolumn{5}{@{}l}{\textbf{(b) VGGT-$\Omega$ on the generated video only}} \\
\addlinespace[2pt]
Method & ATE ($\times100$)$\downarrow$ & RPE-T ($\times1000$)$\downarrow$ & RPE-R ($^\circ$)$\downarrow$ & FoV ($^\circ$)$\downarrow$ \\
\midrule
Vista4D~\cite{vista4d} & \underline{29.91} & \underline{31.63} & \underline{0.302} & \underline{3.73} \\
Manifold4D$^\dagger$~\cite{manifold4d} & 7.36 & 14.34 & 0.183 & 6.75 \\
Holo4D~\cite{holo4d} & 60.16 & 43.40 & 0.330 & 5.32 \\
\methodseparator
\textbf{Ours} & \textbf{22.25} & \textbf{29.23} & \textbf{0.221} & \textbf{2.75} \\
\bottomrule
\end{tabular*}
\end{table*}

\subsection{Native Trajectories}
\label{sec:supp_v4d_native}
We evaluate the same eight methods on the same $110$ pairs with the released Native target cameras.
Native uses the released target extrinsics and intrinsics and preserves the initial offset between source and target cameras, whereas FSFF aligns their first cameras and re-interpolates the target trajectory.
TrajectoryCrafter renders the requested views with its DepthCrafter geometry and original source references. EX-4D uses a masked mesh render for the requested first view. GEN3C and CamCloneMaster condition their first image on source geometry rendered at the requested initial view. Holo4D retains its official depth alignment and translation safety bound, which rescales motion in $64/110$ pairs.
All methods are scored against the released Native cameras with the protocols in \cref{sec:supp_evaluation}, and the co-visible reference and its alpha mask are rendered at the Native target cameras.
Since the co-visible mask varies with the requested cameras, Native and FSFF scores describe different visible regions.

Among methods supporting frame-varying focal lengths (\cref{tab:v4d110_native}), our method achieves the lowest rotation, translation, FoV, and CamMC errors, the best co-visible PSNR, SSIM, and LPIPS, and the best CLIP-V and motion smoothness.
Vista4D has lower FID and FVD, where our method ranks second.

\begin{table*}[t]
\centering
\caption{\textbf{Comparison on Vista4D Native trajectories ($110$ pairs).} Target cameras follow the released trajectories, preserving the initial source--target offset. Metrics follow \cref{sec:supp_evaluation}, and $\Delta$Params follows \cref{tab:v4d110}. $\dagger$: fixed-focal, unranked. Blue: top four (dark to light), \textbf{best}, \underline{second}.}
\label{tab:v4d110_native}
\fontsize{7.5}{9}\selectfont
\setlength{\tabcolsep}{2.06pt}
\begin{tabular}{@{}lccccccccccccc@{}}
\toprule
\multirow{2}{*}{Method} & \multirow{2}{*}{Focal control} & \multicolumn{4}{c}{Camera control} & \multicolumn{3}{c}{Co-visible region} & \multicolumn{4}{c}{Video fidelity} & \multirow{2}{*}{$\Delta$Params (M)$\downarrow$} \\
\cmidrule(lr){3-6}\cmidrule(lr){7-9}\cmidrule(lr){10-13}
 & & Rot.\ ($^\circ$)$\downarrow$ & Trans.$\downarrow$ & FoV ($^\circ$)$\downarrow$ & CamMC$\downarrow$ & $m$PSNR$\uparrow$ & $m$SSIM$\uparrow$ & $m$LPIPS$\downarrow$ & FID$\downarrow$ & FVD$\downarrow$ & CLIP-V$\uparrow$ & Smooth$\uparrow$ & \\
\midrule
GEN3C~\cite{gen3c} & Variable & \cellcolor{rankThree}8.36 & \cellcolor{rankThree}1.366 & \cellcolor{rankThree}7.30 & 21.19 & 11.68 & 0.591 & 0.549 & 114.8 & \cellcolor{rankFour}1211 & 0.658 & \cellcolor{rankTwo}\underline{0.9828} & 1.0 \\
TrajectoryCrafter~\cite{trajectorycrafter} & Variable & 18.11 & 1.754 & 9.82 & \cellcolor{rankFour}20.66 & \cellcolor{rankFour}12.08 & 0.609 & \cellcolor{rankFour}0.541 & \cellcolor{rankThree}98.9 & 1224 & 0.722 & 0.9753 & 75.7 \\
CamCloneMaster~\cite{camclonemaster} & Variable & 27.90 & 2.105 & 9.12 & 32.14 & 11.54 & 0.599 & 0.549 & \cellcolor{rankFour}99.6 & \cellcolor{rankThree}1190 & \cellcolor{rankThree}0.750 & 0.9685 & 0 \\
EX-4D~\cite{ex4d} & Variable & 18.93 & 1.697 & 12.07 & 30.38 & 12.05 & \cellcolor{rankFour}0.617 & 0.544 & 120.8 & 1352 & 0.628 & 0.9744 & 23.1 \\
Vista4D~\cite{vista4d} & Variable & \cellcolor{rankTwo}\underline{4.60} & \cellcolor{rankTwo}\underline{1.202} & \cellcolor{rankTwo}\underline{5.63} & \cellcolor{rankTwo}\underline{10.63} & \cellcolor{rankTwo}\underline{15.60} & \cellcolor{rankTwo}\underline{0.678} & \cellcolor{rankTwo}\underline{0.398} & \cellcolor{rankOne}\textbf{91.5} & \cellcolor{rankOne}\textbf{1136} & \cellcolor{rankTwo}\underline{0.785} & \cellcolor{rankFour}0.9756 & 1071.9 \\
Manifold4D$^\dagger$~\cite{manifold4d} & Fixed & 5.45 & 0.931 & 9.50 & 6.51 & 13.26 & 0.623 & 0.497 & 90.2 & 1142 & 0.766 & 0.9760 & 1051.0 \\
Holo4D~\cite{holo4d} & Variable & \cellcolor{rankFour}9.61 & \cellcolor{rankFour}1.597 & \cellcolor{rankFour}7.48 & \cellcolor{rankThree}19.54 & \cellcolor{rankThree}12.61 & \cellcolor{rankThree}0.621 & \cellcolor{rankThree}0.513 & 99.9 & 1221 & \cellcolor{rankFour}0.727 & \cellcolor{rankThree}0.9820 & 2130.2 \\
\methodseparator
\textbf{Ours} & Variable & \cellcolor{rankOne}\textbf{3.21} & \cellcolor{rankOne}\textbf{1.049} & \cellcolor{rankOne}\textbf{4.97} & \cellcolor{rankOne}\textbf{9.37} & \cellcolor{rankOne}\textbf{16.66} & \cellcolor{rankOne}\textbf{0.725} & \cellcolor{rankOne}\textbf{0.349} & \cellcolor{rankTwo}\underline{94.1} & \cellcolor{rankTwo}\underline{1169} & \cellcolor{rankOne}\textbf{0.794} & \cellcolor{rankOne}\textbf{0.9831} & 536.1 \\
\bottomrule
\end{tabular}
\vspace{-3mm}
\end{table*}

\section{Additional Ablation Results}
\label{sec:supp_ablation_metrics}
The $1.3$B ablation models are trained on $8$ H200 GPUs with an effective global batch size of $8$.
\Cref{tab:ablation_mcv_summary} evaluates the configurations of \cref{tab:ablation_v4d} on $100$ held-out MultiCamVideo pairs with synchronized target recordings.
Unlike Vista4D's rendered-source reference, these recordings directly assess preservation of the recorded scene and event.
The complete configuration F achieves the lowest rotation, translation, and CamMC errors and the best target-view PSNR, SSIM, and LPIPS among A--F.
For the separated adapter-only row, full fine-tuning gives lower translation error and CamMC, higher target-view PSNR and SSIM, and lower LPIPS, so we retain full fine-tuning as the default.

\begin{table}[t]
\centering
\caption{\textbf{MultiCamVideo ablation, $100$ held-out pairs.} Configurations follow \cref{tab:ablation_v4d}, and target-view scores use synchronized target recordings. The separated row uses adapter-only training. Blue: top four over all rows (dark to light), \textbf{best}, \underline{second}.}
\label{tab:ablation_mcv_summary}
\fontsize{8}{10}\selectfont
\setlength{\tabcolsep}{1pt}
\renewcommand{\arraystretch}{1.15}
\resizebox{\columnwidth}{!}{%
\begin{tabular}{@{}lcccccc@{}}
\toprule
 & \multicolumn{3}{c}{Camera control} & \multicolumn{3}{c}{Target-view GT fidelity} \\
\cmidrule(lr){2-4}\cmidrule(lr){5-7}
Variant & Rot.$\downarrow$ & Trans.$\downarrow$ & CamMC$\downarrow$ & PSNR$\uparrow$ & SSIM$\uparrow$ & LPIPS$\downarrow$ \\
\midrule
A: Additive~\cite{recammaster} & 14.27 & 49.43 & 59.90 & 13.68 & 0.4673 & 0.5892 \\
B: Rays~\cite{ucpe} & 9.23 & 43.99 & 49.39 & 14.66 & 0.4916 & 0.5422 \\
C: $+$ surface & \cellcolor{rankFour}3.14 & 23.92 & 25.67 & \cellcolor{rankThree}18.44 & \cellcolor{rankFour}0.6141 & \cellcolor{rankFour}0.3861 \\
D: $+$ mask & 3.57 & \cellcolor{rankFour}17.90 & \cellcolor{rankFour}20.33 & 17.87 & 0.5902 & 0.3962 \\
E: $+$ noise & \cellcolor{rankThree}2.71 & \cellcolor{rankThree}16.38 & \cellcolor{rankThree}17.77 & \cellcolor{rankTwo}\underline{18.97} & \cellcolor{rankTwo}\underline{0.6408} & \cellcolor{rankTwo}\underline{0.3609} \\
F: $+$ appearance & \cellcolor{rankTwo}\underline{2.16} & \cellcolor{rankOne}\textbf{15.38} & \cellcolor{rankOne}\textbf{16.54} & \cellcolor{rankOne}\textbf{19.34} & \cellcolor{rankOne}\textbf{0.6684} & \cellcolor{rankOne}\textbf{0.3548} \\
\methodseparator
F, adapter-only & \cellcolor{rankOne}\textbf{2.14} & \cellcolor{rankTwo}\underline{15.55} & \cellcolor{rankTwo}\underline{16.60} & \cellcolor{rankFour}18.27 & \cellcolor{rankThree}0.6338 & \cellcolor{rankThree}0.3818 \\
\bottomrule
\end{tabular}}
\end{table}

\section{Adapter-Only Training at 14B Scale}
\label{sec:supp_adapter14b}

The main text uses full fine-tuning for the $14$B model.
Since the $1.3$B ablation (\cref{tab:ablation_v4d,tab:ablation_mcv_summary}) shows that adapter-only training reaches results close to the best configuration, we also train a $14$B adapter-only variant to test whether this LoRA-like parameter-efficient training retains the advantages of our method.
Both variants are trained for $10{,}000$ steps with the default sampling setting (\cref{sec:supp_training}) and retain all components of our method, including the unified camera--geometry positional encoding and surface-anchored noise.
Adapter-only fine-tuning updates only the spatial attention adapter (\cref{sec:supp_pe}) and freezes the remaining weights.

As shown in \cref{tab:supp_adapter14b_o20}, adapter-only fine-tuning stays close to full fine-tuning in camera control and achieves even higher co-visible PSNR and SSIM and lower LPIPS.
Compared with the baselines supporting frame-varying focal lengths, it achieves the lowest FoV error, the best co-visible PSNR, SSIM, and LPIPS, and the best motion smoothness, and matches the best rotation error.
Our correspondence injection therefore retains its advantages under parameter-efficient training.

\begin{table*}[!t]
\centering
\caption{\textbf{14B adapter-only fine-tuning on Vista4D ($110$ FSFF pairs).} Baseline and full fine-tuning rows are taken from \cref{tab:v4d110}. Both of our variants are trained for $10{,}000$ steps and use the default sampling setting. Focal control indicates support for frame-varying focal lengths. $\dagger$: fixed-focal, unranked. Blue: top four among methods supporting frame-varying focal lengths (dark to light), \textbf{best}, \underline{second}.}
\label{tab:supp_adapter14b_o20}
\fontsize{7.5}{9}\selectfont
\setlength{\tabcolsep}{5.93pt}
\begin{tabular}{@{}l*{11}{c}@{}}
\toprule
\multirow{2}{*}{Method} & \multirow{2}{*}{Focal control} & \multicolumn{3}{c}{Camera control} & \multicolumn{3}{c}{Co-visible region} & \multicolumn{4}{c}{Video fidelity} \\
\cmidrule(lr){3-5}\cmidrule(lr){6-8}\cmidrule(lr){9-12}
& & Rot.\ ($^\circ$)$\downarrow$ & Trans.$\downarrow$ & FoV ($^\circ$)$\downarrow$ & $m$PSNR$\uparrow$ & $m$SSIM$\uparrow$ & $m$LPIPS$\downarrow$ & FID$\downarrow$ & FVD$\downarrow$ & CLIP-V$\uparrow$ & Smooth$\uparrow$ \\
\midrule
GEN3C~\cite{gen3c} & Variable & 5.27 & \cellcolor{rankFour}0.681 & \cellcolor{rankFour}4.63 & 14.46 & 0.593 & 0.415 & 66.0 & 879 & 0.808 & \cellcolor{rankFour}0.9793 \\
TrajectoryCrafter~\cite{trajectorycrafter} & Variable & 5.87 & 0.855 & 7.96 & 13.80 & 0.572 & 0.444 & 66.1 & \cellcolor{rankThree}864 & \cellcolor{rankFour}0.823 & 0.9769 \\
CamCloneMaster~\cite{camclonemaster} & Variable & 9.96 & 0.969 & 6.97 & 13.50 & 0.564 & 0.450 & \cellcolor{rankOne}\textbf{60.5} & \cellcolor{rankOne}\textbf{812} & \cellcolor{rankOne}\textbf{0.879} & 0.9742 \\
EX-4D~\cite{ex4d} & Variable & 10.37 & 1.029 & 10.71 & 13.77 & 0.578 & 0.451 & 72.0 & \cellcolor{rankTwo}\underline{862} & 0.775 & 0.9725 \\
Vista4D~\cite{vista4d} & Variable & \cellcolor{rankTwo}\underline{2.55} & \cellcolor{rankTwo}\underline{0.532} & \cellcolor{rankThree}4.17 & \cellcolor{rankThree}17.16 & \cellcolor{rankThree}0.649 & \cellcolor{rankThree}0.335 & \cellcolor{rankFour}64.0 & 874 & \cellcolor{rankThree}0.831 & 0.9727 \\
Manifold4D$^\dagger$~\cite{manifold4d} & Fixed & 1.54 & 0.317 & 6.51 & 14.64 & 0.576 & 0.412 & 62.1 & 923 & 0.816 & 0.9744 \\
Holo4D~\cite{holo4d} & Variable & \cellcolor{rankFour}3.44 & 0.858 & 5.08 & \cellcolor{rankFour}14.56 & \cellcolor{rankFour}0.595 & \cellcolor{rankFour}0.402 & \cellcolor{rankThree}63.5 & 892 & 0.821 & \cellcolor{rankThree}0.9796 \\
\methodseparator
\textbf{Ours}, full fine-tuning & Variable & \cellcolor{rankOne}\textbf{1.87} & \cellcolor{rankOne}\textbf{0.488} & \cellcolor{rankOne}\textbf{3.54} & \cellcolor{rankTwo}\underline{18.00} & \cellcolor{rankTwo}\underline{0.694} & \cellcolor{rankTwo}\underline{0.288} & \cellcolor{rankTwo}\underline{62.3} & \cellcolor{rankFour}865 & \cellcolor{rankTwo}\underline{0.853} & \cellcolor{rankOne}\textbf{0.9809} \\
\textbf{Ours}, adapter-only & Variable & \cellcolor{rankTwo}\underline{2.55} & \cellcolor{rankThree}0.565 & \cellcolor{rankTwo}\underline{3.95} & \cellcolor{rankOne}\textbf{18.48} & \cellcolor{rankOne}\textbf{0.709} & \cellcolor{rankOne}\textbf{0.284} & 74.4 & 915 & 0.790 & \cellcolor{rankTwo}\underline{0.9804} \\
\bottomrule
\end{tabular}
\end{table*}

\section{Large Camera Motion with Varying Intrinsics}
\label{sec:supp_large_motion_zoom}

\Cref{sec:exp_bigrot} of the main text stress-tests camera control beyond source coverage, where the target views share little or no overlap with the source video and projected appearance guidance is sparse or absent.
We further challenge this setting by adding large focal-length changes to the large camera motions.
Starting from the benchmark in \cref{sec:supp_bigrot}, we construct $47$ camera and focal-length trajectories across $36$ source videos.
Each pair shares the source video, target extrinsics, and initial intrinsics with its original counterpart.
We transfer relative focal-length curves from the Vista4D and DAVIS evaluations while keeping the target principal point at each frame.
The ratio of maximum to minimum focal length ranges from $1.49\times$ to $4.02\times$.
Camera control and co-visible quality follow the protocols in \cref{sec:supp_evaluation}.
Since many requested views retain only sparse projected source content, co-visible scores are computed on the $2{,}167$ of $2{,}303$ frames with projected source observations, and the remaining frames have no source overlap.

\begin{table}[!t]
\centering
\caption{\textbf{Large camera motion with varying focal length ($47$ pairs).} Focal control indicates support for frame-varying focal lengths. Rot.\ and FoV are in degrees. $\dagger$: fixed-focal, unranked. Blue: top three among variable-focal methods (dark to light), \textbf{best}, \underline{second}.}
\label{tab:supp_large_motion_zoom}
\fontsize{8}{10}\selectfont
\setlength{\tabcolsep}{2pt}
\resizebox{\columnwidth}{!}{%
\begin{tabular}{@{}l*{8}{c}@{}}
\toprule
\multirow{2}{*}{Method} & \multirow{2}{*}{\makecell{Focal\\control}}
& \multicolumn{4}{c}{Camera control}
& \multicolumn{3}{c}{Co-visible region} \\
\cmidrule(lr){3-6}\cmidrule(lr){7-9}
& & Rot.$\downarrow$ & Trans.$\downarrow$ & FoV$\downarrow$ & CamMC$\downarrow$
& $m$PSNR$\uparrow$ & $m$SSIM$\uparrow$ & $m$LPIPS$\downarrow$ \\
\midrule
Vista4D~\cite{vista4d} & Variable & \cellcolor{rankThree}7.08 & \cellcolor{rankTwo}\underline{0.772} & \cellcolor{rankThree}8.49 & \cellcolor{rankTwo}\underline{16.86} & \cellcolor{rankTwo}\underline{16.78} & \cellcolor{rankTwo}\underline{0.718} & \cellcolor{rankTwo}\underline{0.315} \\
Manifold4D$^\dagger$~\cite{manifold4d} & Fixed & 4.77 & 0.513 & 10.46 & 9.13 & 14.33 & 0.650 & 0.409 \\
Holo4D~\cite{holo4d} & Variable & \cellcolor{rankTwo}\underline{6.17} & \cellcolor{rankThree}0.871 & \cellcolor{rankTwo}\underline{7.96} & \cellcolor{rankThree}21.90 & \cellcolor{rankThree}15.47 & \cellcolor{rankThree}0.690 & \cellcolor{rankThree}0.350 \\
\methodseparator
\textbf{Ours} & Variable & \cellcolor{rankOne}\textbf{4.03} & \cellcolor{rankOne}\textbf{0.644} & \cellcolor{rankOne}\textbf{6.19} & \cellcolor{rankOne}\textbf{13.47} & \cellcolor{rankOne}\textbf{20.19} & \cellcolor{rankOne}\textbf{0.804} & \cellcolor{rankOne}\textbf{0.230} \\
\bottomrule
\end{tabular}}
\end{table}

\begin{figure*}[!t]
\centering
\includegraphics[width=\textwidth]{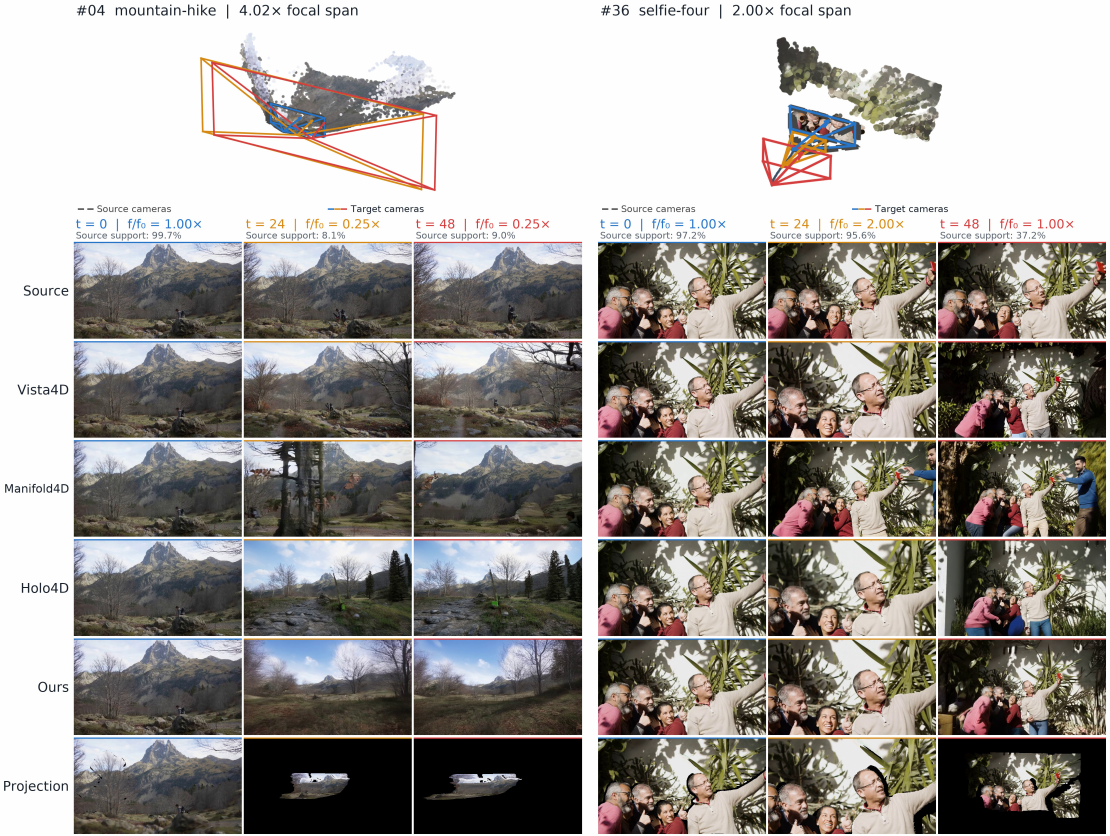}
\caption{\textbf{Combined translation and zoom.} The top panels show the source point clouds and the source and requested target cameras at frames $0$, $24$, and $48$. Dark-gray dashed frusta denote source cameras, and colored solid frusta denote the target cameras. Focal ratios in the column headers are relative to the initial target focal length. The frustum opening follows each camera's field of view, so a shorter focal length gives a wider frustum. Projection visualizes the available source support. Our method follows both the camera motion and the requested focal-length change, whereas the compared methods show clear misalignment. In the left example, Vista4D and Manifold4D are misaligned with the projection and do not follow the change in intrinsics, and Holo4D shows artifacts.}
\label{fig:supp_large_motion_zoom_a}
\end{figure*}

\begin{figure*}[!t]
\centering
\includegraphics[width=\textwidth]{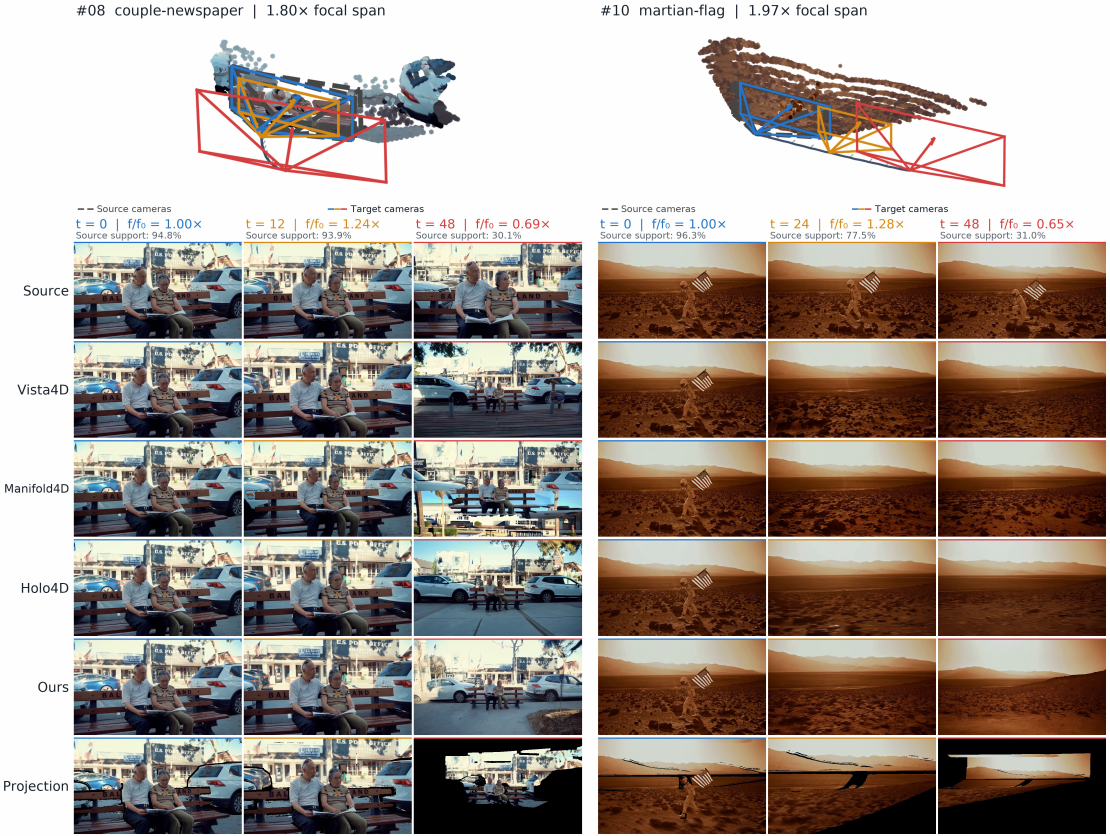}
\caption{\textbf{Translation with a reversal in zoom direction.} The two examples use backward and sideways motion, respectively. For couple-newspaper (left), we show frame $12$ in the middle column to capture the peak focal length. The remaining layout follows \cref{fig:supp_large_motion_zoom_a}. Our method follows both the camera motion and the requested focal-length change. In the last column of the left example, Manifold4D does not follow the focal-length change, and the lower half of its frame shows artifacts.}
\label{fig:supp_large_motion_zoom_b}
\end{figure*}

\begin{figure}[!t]
\centering
\includegraphics[width=\columnwidth]{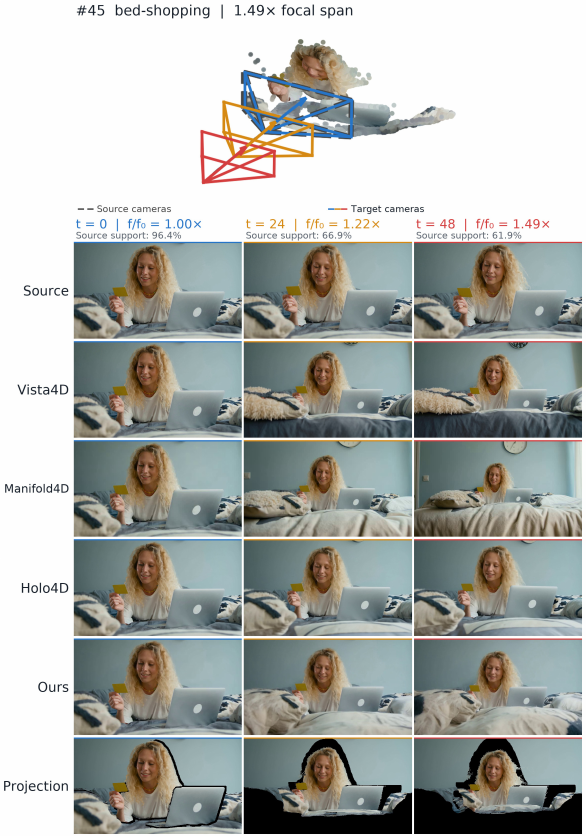}
\caption{\textbf{Backward motion with zoom-in.} The target focal length increases as the requested camera pulls back, so the subject should keep nearly the same size. The fixed-focal Manifold4D cannot change its intrinsics, so the person shrinks as the camera pulls back. Our method follows the focal-length change, and the person keeps nearly the same size, consistent with the projection. The layout follows \cref{fig:supp_large_motion_zoom_a}.}
\label{fig:supp_large_motion_zoom_c}
\end{figure}

\Cref{tab:supp_large_motion_zoom} shows that our method leads the variable-focal methods on all four camera-control metrics and all three co-visible metrics.
\Cref{fig:supp_large_motion_zoom_a,fig:supp_large_motion_zoom_b,fig:supp_large_motion_zoom_c} show five requests.
In mountain-hike, the example with the strongest requested zoom-out, our result follows the zoom-out more closely than Vista4D.

\section{Image-to-Video Reshooting}
\label{sec:supp_i2v}
Our framework is trained for video-to-video (V2V) reshooting, where the source clip provides observations of the scene over time. We also study how far the same framework can go when only a single source image is available (I2V). A single view still provides observed surfaces that can ground source--target correspondence in both attention and the starting state of generation. We therefore use the same V2V checkpoint for image-to-video reshooting, estimating scene geometry from the source image alone and generating a video along the specified camera trajectory, including changes in focal length.

Given the first source image, its camera, and a requested target trajectory, we generate a $49$-frame video. We use the same $110$ Vista4D pairs with both the FSFF and Native trajectories (\cref{sec:supp_v4d_native}).

\noindent\textbf{Baselines.} We adapt three state-of-the-art V2V reshooting methods to the single-image setting: Vista4D~\cite{vista4d}, Holo4D~\cite{holo4d}, and Manifold4D~\cite{manifold4d}. We repeat the source image and camera for video inputs and construct static geometry or tracks from that image alone.
We also compare with two state-of-the-art I2V methods, GEN3C~\cite{gen3c} and SCoPE~\cite{scope}. In the released single-image inference configurations used in our evaluation, GEN3C and SCoPE take the input image as the first-frame condition. We therefore evaluate both methods in the FSFF setting, where the first target camera is aligned with the source camera. Our method and all three adapted V2V baselines run in both settings.
Manifold4D and SCoPE use fixed intrinsics and are ranked as described in \cref{sec:supp_evaluation}.

\noindent\textbf{Evaluation metrics.} We score all outputs in a common $480\times832$ framing and transform camera intrinsics through the same crop and resize.
For camera control, Pi3X~\cite{pi3} jointly reconstructs the source image and the output clip. We compare the requested and estimated cameras over the subsequent $48$ frames, expressing each trajectory relative to its first target frame and aligning translation scale using valid static source depth. We report rotation error (Rot.), squared translation error (Trans.$^2$), the mean Frobenius distance between relative world-to-camera poses (CamMC), and vertical field-of-view error (FoV). Unlike \cref{sec:supp_evaluation}, CamMC here averages the per-frame distances without per-trajectory normalization, so I2V and V2V values are not directly comparable. In the I2V Native setting, Holo4D's translation bound rescales motion in two pairs, which are scored against the original requests.
For co-visible appearance, we compute $m$PSNR, $m$SSIM, and $m$LPIPS against a common projection of the source image using its depth and static mask. The mask covers $33.58\%$ of pixels on average in FSFF and $21.44\%$ in Native.

\noindent\textbf{Results and analysis.} \Cref{tab:supp_i2v_fsff,tab:supp_i2v_native} report means over the pairs valid for every method within each metric. All methods generate all $110$ pairs in both settings, and every FSFF metric uses all of them. In Native, Trans.$^2$ and CamMC exclude three target paths with near-zero translation, and the co-visible metrics exclude five pairs without valid pixels in the shared co-visible reference, leaving $107$ and $105$ pairs, respectively.
The gains in camera control and co-visible appearance extend to single-image reshooting. Among methods supporting frame-varying focal lengths, ours achieves the lowest errors on all four camera metrics in FSFF and on Rot., CamMC, and FoV in Native, with comparable Native translation error to Vista4D. It also leads all three co-visible appearance metrics in both settings, improving $m$PSNR over the next-best method by $4.43$\,dB in FSFF and $6.65$\,dB in Native.
These gains indicate that our correspondence injection remains effective when the observed geometry comes from a single view.

\begin{table}[t]
\centering
\caption{\textbf{Single-image reshooting with FSFF trajectories.} Six methods, $110$ matched pairs per metric. $\dagger$: fixed-focal, unranked in camera control. Co-visible ranks include all methods. Rot.\ and FoV are in degrees. Blue: top three (dark to light), \textbf{best}, \underline{second}.}
\label{tab:supp_i2v_fsff}
\fontsize{7.5}{9}\selectfont
\setlength{\tabcolsep}{2pt}
\resizebox{\columnwidth}{!}{%
\begin{tabular}{@{}llccccccc@{}}
\toprule
\multirow{2}{*}{Method} & \multirow{2}{*}{\makecell{Focal\\control}} & \multicolumn{4}{c}{Camera control} & \multicolumn{3}{c}{Co-visible region} \\
\cmidrule(lr){3-6}\cmidrule(lr){7-9}
 & & Rot.$\downarrow$ & Trans.$^2$$\downarrow$ & CamMC$\downarrow$ & FoV$\downarrow$ & $m$PSNR$\uparrow$ & $m$SSIM$\uparrow$ & $m$LPIPS$\downarrow$ \\
\midrule
Vista4D~\cite{vista4d} & Variable & 4.49 & \cellcolor{rankTwo}\underline{7.883} & \cellcolor{rankTwo}\underline{1.527} & \cellcolor{rankThree}4.640 & 18.88 & 0.8578 & 0.1985 \\
Holo4D~\cite{holo4d} & Variable & \cellcolor{rankTwo}\underline{3.83} & \cellcolor{rankThree}8.019 & \cellcolor{rankThree}1.555 & 5.100 & \cellcolor{rankTwo}\underline{20.76} & \cellcolor{rankThree}0.8864 & \cellcolor{rankTwo}\underline{0.1319} \\
GEN3C~\cite{gen3c} & Variable & \cellcolor{rankThree}4.18 & 18.629 & 2.153 & \cellcolor{rankTwo}\underline{4.636} & \cellcolor{rankThree}20.69 & \cellcolor{rankTwo}\underline{0.8911} & \cellcolor{rankThree}0.1767 \\
Manifold4D$^\dagger$~\cite{manifold4d} & Fixed & \cellcolor{excludedrow}1.82 & \cellcolor{excludedrow}3.568 & \cellcolor{excludedrow}0.531 & \cellcolor{excludedrow}6.369 & 18.46 & 0.8566 & 0.2286 \\
SCoPE$^\dagger$~\cite{scope} & Fixed & \cellcolor{excludedrow}9.66 & \cellcolor{excludedrow}5.993 & \cellcolor{excludedrow}1.493 & \cellcolor{excludedrow}6.844 & 13.78 & 0.8009 & 0.3932 \\
\methodseparator
\textbf{Ours} & Variable & \cellcolor{rankOne}\textbf{2.41} & \cellcolor{rankOne}\textbf{5.935} & \cellcolor{rankOne}\textbf{1.170} & \cellcolor{rankOne}\textbf{3.426} & \cellcolor{rankOne}\textbf{25.19} & \cellcolor{rankOne}\textbf{0.9334} & \cellcolor{rankOne}\textbf{0.1027} \\
\bottomrule
\end{tabular}}
\end{table}

\begin{table}[t]
\centering
\caption{\textbf{Single-image reshooting with Native trajectories.} Four methods. Valid pair counts are given in \cref{sec:supp_i2v}. $\dagger$: fixed-focal, unranked in camera control. Co-visible ranks include all methods. Rot.\ and FoV are in degrees. Blue: top three (dark to light), \textbf{best}, \underline{second}.}
\label{tab:supp_i2v_native}
\fontsize{7.5}{9}\selectfont
\setlength{\tabcolsep}{2pt}
\resizebox{\columnwidth}{!}{%
\begin{tabular}{@{}llccccccc@{}}
\toprule
\multirow{2}{*}{Method} & \multirow{2}{*}{\makecell{Focal\\control}} & \multicolumn{4}{c}{Camera control} & \multicolumn{3}{c}{Co-visible region} \\
\cmidrule(lr){3-6}\cmidrule(lr){7-9}
 & & Rot.$\downarrow$ & Trans.$^2$$\downarrow$ & CamMC$\downarrow$ & FoV$\downarrow$ & $m$PSNR$\uparrow$ & $m$SSIM$\uparrow$ & $m$LPIPS$\downarrow$ \\
\midrule
Vista4D~\cite{vista4d} & Variable & \cellcolor{rankThree}7.06 & \cellcolor{rankOne}\textbf{16.692} & \cellcolor{rankThree}2.011 & \cellcolor{rankTwo}\underline{6.902} & \cellcolor{rankThree}17.18 & \cellcolor{rankThree}0.9022 & \cellcolor{rankThree}0.2315 \\
Holo4D~\cite{holo4d} & Variable & \cellcolor{rankTwo}\underline{6.57} & \cellcolor{rankThree}16.896 & \cellcolor{rankTwo}\underline{2.009} & \cellcolor{rankThree}7.696 & \cellcolor{rankTwo}\underline{17.45} & \cellcolor{rankTwo}\underline{0.9081} & \cellcolor{rankTwo}\underline{0.2031} \\
Manifold4D$^\dagger$~\cite{manifold4d} & Fixed & \cellcolor{excludedrow}4.42 & \cellcolor{excludedrow}2.607 & \cellcolor{excludedrow}0.802 & \cellcolor{excludedrow}9.672 & 15.93 & 0.8973 & 0.2842 \\
\methodseparator
\textbf{Ours} & Variable & \cellcolor{rankOne}\textbf{4.47} & \cellcolor{rankTwo}\underline{16.738} & \cellcolor{rankOne}\textbf{1.828} & \cellcolor{rankOne}\textbf{4.867} & \cellcolor{rankOne}\textbf{24.10} & \cellcolor{rankOne}\textbf{0.9561} & \cellcolor{rankOne}\textbf{0.1111} \\
\bottomrule
\end{tabular}}
\end{table}

\begin{figure*}[p]
    \centering
    \includegraphics[width=\textwidth]{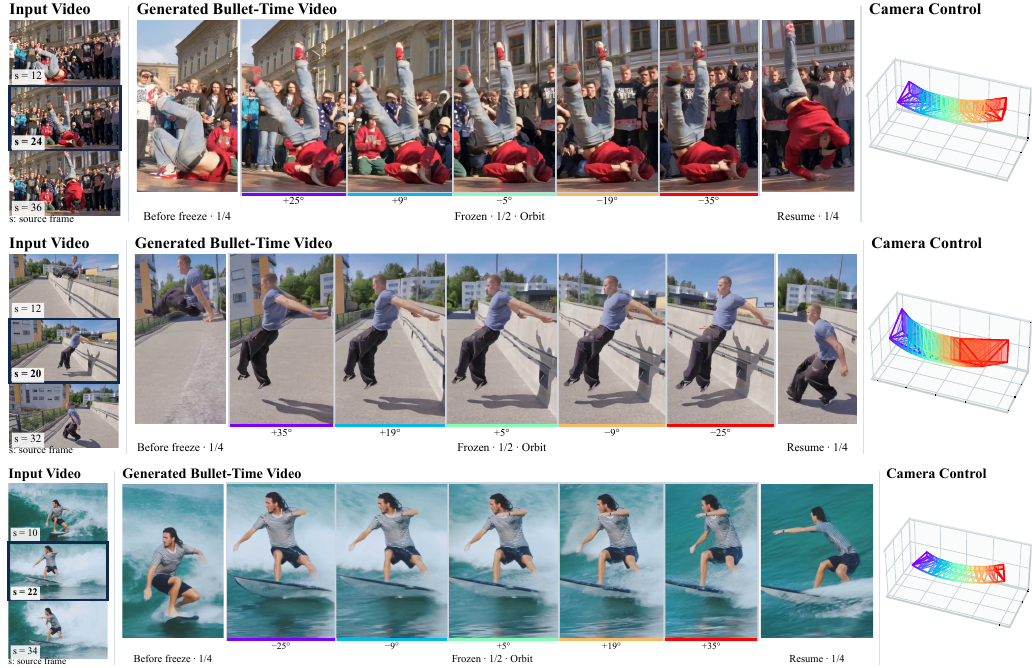}
    \caption{\textbf{Bullet-time reshooting.} Rows show Breakdance, Parkour, and Wave Turn from top to bottom. The middle sequence in each row shows different camera viewpoints at a fixed source timestamp, flanked by frames before the freeze and after motion resumes. The requested camera trajectory is shown on the right. The subject's pose stays consistent across viewpoints.}
    \label{fig:supp_bullet_time}
\vspace{1.5mm}
    \centering
    \includegraphics[width=0.8\textwidth]{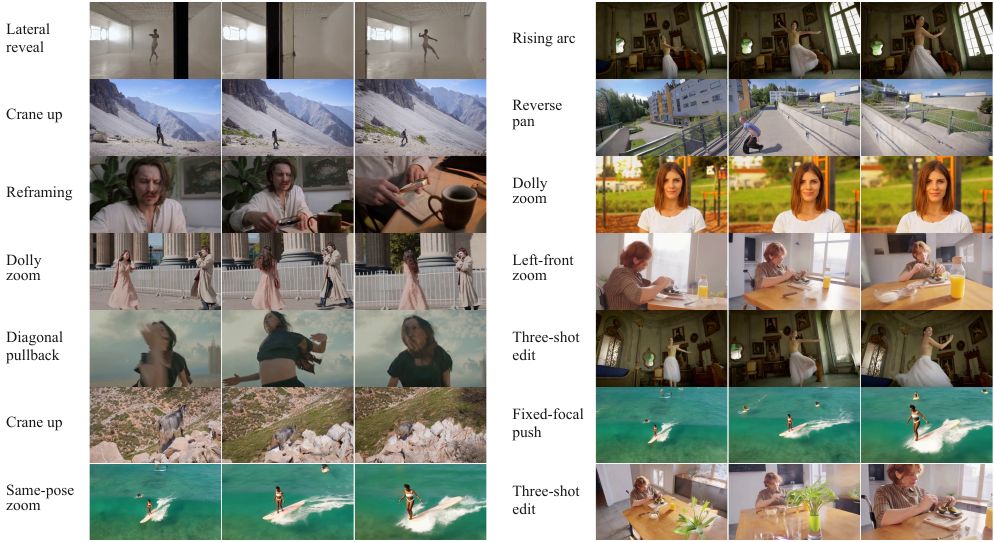}
    \caption{\textbf{Artistic camera movement.} Each example reshoots a source video with the camera movement labeled on the left, including zoom-based shots such as dolly zooms and same-pose zooms that require frame-varying focal lengths. For each single-shot clip, we show representative frames from the beginning, middle, and end. For each three-shot edit (ballet and kitchen), we show one frame from each shot.}
    \label{fig:supp_artistic_camera}
\end{figure*}

\section{Applications}
\label{sec:supp_applications}
Accurate joint control of camera pose and focal length, together with the preservation of source appearance, makes our method useful well beyond reproducing a requested trajectory.
Since the unified camera--geometry encoding relates each target frame to the observed surfaces under its own extrinsics and intrinsics, the target camera can be specified freely in time, pose, and focal length, and our method achieves the most accurate camera and focal-length control among the compared methods (\cref{tab:v4d110}).
We demonstrate two downstream applications enabled by this control: bullet-time reshooting (\cref{sec:supp_bullet_time}), which decouples the source timestamp from the camera motion, and artistic camera movement (\cref{sec:supp_artistic_camera}), which combines pose and focal-length changes into cinematic shots such as the dolly zoom.

\subsection{Bullet-Time Reshooting}
\label{sec:supp_bullet_time}
Bullet-time reshooting freezes the action at a chosen moment while the camera orbits the subject, and then lets the motion resume.
Since our correspondence links the target cameras to observed surfaces, it remains valid when the source timestamp is held fixed and only the camera moves.
During the orbit, we keep the source timestamp fixed for both video and geometry
conditioning while updating the target camera pose at each output frame.
After the orbit, the source timeline resumes from the next frame.
We generate the entire sequence in a single pass.

Figure~\ref{fig:supp_bullet_time} shows that the subject's pose stays consistent
as the viewpoint changes. The breakdancer remains inverted, the parkour athlete
is suspended mid-vault, and the surfer holds their stance on the board.
The frames after the orbit show the parkour athlete landing and the surfer
continuing to ride.

\subsection{Artistic Camera Movement}
\label{sec:supp_artistic_camera}
Video-to-video reshooting lets filmmakers change how a recorded action is presented after capture.
By controlling the target camera pose and focal length, we can reveal parts of the scene, redirect attention through reframing, and produce shots at different scales and viewpoints from the same source clip.

Figure~\ref{fig:supp_artistic_camera} illustrates rising arcs, crane-up shots, reverse pans, lateral reveals, and reframing, along with push-ins at a fixed focal length, diagonal pullbacks, left-front zooms, same-pose zooms, and dolly zooms.
In a dolly zoom, we coordinate camera translation and focal length to keep the subject approximately the same size while changing the background perspective.
These zoom-based shots require frame-varying focal lengths, which fixed-focal methods cannot produce. Our unified camera--geometry encoding controls focal length together with camera pose, and our method has the lowest FoV error among the compared methods (\cref{tab:v4d110}), so the requested zooms are followed closely.

The ballet and kitchen examples show how several reshot views can be edited into a three-shot sequence.
In the kitchen, a high-angle establishing shot introduces the workspace, a side view shows the operation, and a push-in draws attention to the hands.
The edit follows the order of the original action.

\end{document}